\documentclass[letterpaper]{article} 
\usepackage{aaai2027}  
\usepackage[hyphens]{url}  
\usepackage{graphicx} 
\usepackage{natbib}  
\usepackage{caption} 
\usepackage{algorithm}
\usepackage{algorithmic}

\usepackage{newfloat}
\usepackage{listings}
\DeclareCaptionStyle{ruled}{labelfont=normalfont,labelsep=colon,strut=off} 
\floatstyle{ruled}
\newfloat{listing}{tb}{lst}{}
\floatname{listing}{Listing}

\usepackage{booktabs}

\nocopyright
\usepackage{booktabs}

\usepackage{framed}
\usepackage{amsthm}
\usepackage{amsfonts}
\usepackage{amsmath}
\usepackage{mathtools}
\usepackage{mathrsfs}
\usepackage{booktabs}
\usepackage{bm}
\usepackage{framed}
\usepackage[switch]{lineno}
\usepackage{lipsum}
\usepackage{multirow}
\usepackage{appendix}

\usepackage{enumitem}
\usepackage{subfigure}
\usepackage{booktabs}
\usepackage{tabularx}
\usepackage{array}

\newtheorem{theorem}{Theorem}
\newtheorem{lemma}{Lemma}
\newtheorem{definition}{Definition}

\newcommand{\bmx}{\bm{x}}
\newcommand{\bmy}{\bm{y}}
\newcommand{\bmz}{\bm{z}}

\newcommand{\bmr}{\bm{r}}

\title{Beyond Duplicates: A Theoretical Understanding of Why Maintaining Diversity in the Decision Space Matters in MOEAs}
\author {
    Zeqiong Lv\textsuperscript{\rm 1,\rm 2},
    Shengjie Ren\textsuperscript{\rm 1,\rm 2},
    Zimin Liang\textsuperscript{\rm 3},
    Miqing Li\textsuperscript{\rm 3},
    Chao Qian\textsuperscript{\rm 1,\rm 2}
}
\affiliations {
    \textsuperscript{\rm 1}State Key Laboratory of Novel Software Technology, Nanjing University, Nanjing 210023, China\\
    \textsuperscript{\rm 2}School of Artificial Intelligence, Nanjing University, Nanjing 210023, China\\
    \textsuperscript{\rm 3}School of Computer Science, University of Birmingham, Birmingham B15 2TT, U.K.\\
    lvzq@nju.edu.cn, rensj@lamda.nju.edu.cn, zimin.liang@outlook.com, m.li.8@bham.ac.uk, qianc@nju.edu.cn
}

\begin{document}

\maketitle

\begin{abstract}
    Multi-objective evolutionary algorithms (MOEAs) maintain diversity in the objective space to obtain a well-distributed approximation of the Pareto front (PF) and provide the decision-maker with diverse trade-off solutions. However, maintaining objective-space diversity alone may be insufficient to guide the search towards different undeveloped regions, particularly in multimodal multi-objective optimization problems (MMOPs), where multiple (local) Pareto optimal solution sets exist. In recent years, maintaining diversity in the decision space (aka the solution space) has received increasing attention in the design of MOEAs. However, its theoretical understanding, particularly through running time analysis, has lagged behind. Existing theoretical studies have primarily focused on distinguishing between duplicates, namely, different solutions that share the same objective vector, a relatively rare case in multi-objective optimization. In this paper, we attempt to address this issue by theoretically investigating the effectiveness of maintaining solution-space diversity for different objective vectors. Specifically, we define an MMOP benchmark, Jump$_k$COCZ$_l$ (where $k$ denotes the jump length and $l+1$ is the size of PF) with multiple local and global Pareto-optimal solution sets, and analyze the upper bounds on the expected running time of the popular MOEA, SMS-EMOA, with and without three classical diversity mechanisms: total Hamming distance maximization (THDM), convex hull maximization (CHM), and Hamming fitness sharing (HFS). Our theoretical results show that, for constant problem and algorithm parameters, maintaining decision-space diversity can reduce the upper bound on the expected running time from $O(n^k)$ to $O(n\log n+4^k)$ with THDM or HFS, and to $O(n^2+4^k)$ with CHM. This suggests a benefit of maintaining decision-space diversity. Experiments on four well-known practical optimization problems (multi-objective 0-1 Knapsack, TSP, QAP, and NK-landscape problems) under realistic settings further show that our theoretical findings generally hold in practice.
\end{abstract}

\section{Introduction}

    Multi-objective optimization problems (MOPs) involve multiple objectives that are often conflicting and must be optimized simultaneously. Unlike single-objective optimization, an MOP generally has no single solution that is best for all objectives. Instead, it aims to obtain a set of Pareto-optimal solutions that represent the best trade-offs among objectives. The corresponding objective vectors of the solutions constitute the Pareto front (PF) in the objective space. Multi-objective evolutionary algorithms (MOEAs) have become a major approach to solving MOPs~\cite{coello2007evolutionary,zhou2019evolutionary}. To provide decision makers with a broad set of trade-off solutions, MOEAs design various mechanisms to maintain diversity in the objective space. Examples include nearest-neighbor distances in SPEA2~\cite{zitzler2001spea2}, crowding distance in NSGA-II~\cite{deb-tec02-nsgaii}, hypervolume contributions in SMS-EMOA~\cite{beume2007sms}, weight vectors in MOEA/D~\cite{zhang2007moea}, and reference directions in NSGA-III~\cite{deb2014nsgaiii}.
    These methods compare and select solutions using objective-space information, aiming to obtain a well-converged and well-distributed approximation of the PF that supports informed decision-making.
    However, objective-space diversity alone may not be enough to guide the search toward different unexplored regions, as solutions far apart in the decision space may map to nearby points in the objective space.

    Maintaining diversity in the decision space is particularly important for multimodal MOPs (MMOPs) that are frequently encountered in the real world. Such problems contain at least one local Pareto-optimal solution or multiple Pareto-optimal solutions mapping to the same point on the PF~\cite{liu2018multimodal,liu2020DeciDistanceMMOP,grimme2021peeking,rodriguez2024finding}. For MMOPs with local Pareto optima, crossover can combine complementary genetic information from different parents to generate offspring that cross a fitness gap. 
    When the local PF is wide, i.e., contains many objective vectors, retaining solutions that cover the front may also preserve genotypic diversity.  However, when the local PF is narrow, i.e., contains few objective vectors, even solutions covering the entire front may be genetically similar and offer little complementary information for crossover. 
    To help retain complementary parents, we supplement objective-space diversity maintenance by considering genotypic differences throughout the population, particularly between solutions with different objective vectors.
    
    Several existing MOEAs explicitly maintain diversity in the decision space. Representative approaches incorporate solution-space information through distance-based density estimation~\cite{hu2018incorporation,liu2020DeciDistanceMMOP}, clustering~\cite{ma2015decisionClusteringMOEADVA,zhang2016decisionClustering}, and niching~\cite{liang2016multimodal,tanabe2019niching,zhang2021niching}. By estimating local density, partitioning the population, or restricting competition among nearby solutions, these approaches preserve sparsely distributed solutions in the decision space and have been empirically shown to facilitate the discovery of multiple distinct solution sets with equivalent objective performance and accelerate the search.

    Running time analysis provides a theoretical perspective on the search behavior of MOEAs, with early studies focusing on simple algorithms such as SEMO and GSEMO~\cite{Giel03,LaumannsTEC04,Neumann07,bian2018tools}. Later work analyzed reproduction operators~\cite{Qian13,doerr2021ojzj,dang2023crossover,doerr2023crossover,opris2025crossover}, population update~\cite{bian25stochastic,opris2025first_NSGAIII_SPU}, archiving~\cite{bian2024archive,ren2025archive,ren2026archive}, selection hyper-heuristics~\cite{qian-ppsn16-hyper}, dual-population~\cite{jiang2026one}, and interactive mechanisms~\cite{lu2024imoea} on synthetic and combinatorial problems, primarily in binary spaces but also in integer spaces~\cite{doerr2025runtime,sun2026theoretical}. Other studies considered practical MOEAs whose environmental selection maintains objective-space diversity, including NSGA-II~\cite{bian2022better,doerr2023ojzj,zheng2023mathematical}, SMS-EMOA~\cite{zheng2024sms,bian25stochastic}, NSGA-III~\cite{wietheger23nsgaiii}, and SPEA2~\cite{Ren2024spea2}. Very recently, refined tie-breaking rules for improving objective-space diversity have also been analyzed in NSGA-II~\cite{doerr2025speeding}, by distributing individuals as evenly as possible across objective vectors, and in SPEA2~\cite{dang2026spea2}, by successively comparing nearest-neighbor distances to preserve the diversity of dominated solutions.

    To the best of our knowledge, decision-space diversity has received very limited attention in the theoretical analysis of MOEAs.
    Ren et al.~\shortcite{ren2024multimodel} focused on duplicates in the objective space, i.e., different solutions that share the same objective vector, and retained the two solutions with the largest Hamming distance for each objective vector. Since decision-space diversity is maintained separately for each objective vector, genotypic differences between solutions with different objective vectors are ignored.
    Dang et al.~\shortcite{dang2024illustrating,dang2026runtime} analyzed duplicate elimination in NSGA-II, i.e., genotypically identical solutions are preferentially removed. Their results demonstrate the benefit of avoiding exact duplicates, but the mechanism treats all non-identical solutions equally, regardless of their genotypic distance. It therefore remains theoretically unclear whether increasing genotypic differences across different objective vectors can improve the performance of MOEAs on MMOPs.

    In contrast, in the single-objective case, the effectiveness of mechanisms that increase genotypic distance has been studied more extensively through running time analysis~\cite{friedrich2009analysis,moraglio2012runtime,dang2016escaping,dang2018diversity}, as part of a broader line of research on population diversity~\cite{dang2016escaping,doerr2024diversity,opris2026diversity}. These methods include promoting genotypic uniqueness~\cite{oliveto2008analysis,lehre2011crossover}, increasing genotypic distance, and maintaining diversity through parallelism~\cite{dang2016escaping}. The second type is most relevant to our study and includes total Hamming distance maximization~\cite{dang2016escaping}, fitness sharing~\cite{friedrich2009analysis}, and convex hull maximization~\cite{moraglio2012runtime}, which are typically used to break ties among solutions with equal fitness. Dang et al.~\shortcite{dang2016escaping,dang2018diversity} analyzed these mechanisms for the $(\mu+1)$ genetic algorithm on Jump. Their analysis shows that once the population contains two complementary local optima, crossover can recombine favorable genetic material, increasing the probability of crossing the fitness valley and generating a global optimum. However, the resulting running time bounds and their underlying proof arguments rely on single-objective selection and cannot be directly applied to MOEAs, where survival is jointly affected by Pareto dominance, objective-space diversity, and competition among nondominated solutions with different objective vectors.

    In this paper, we theoretically study, through running time analysis, how decision-space diversity affects the search of MOEAs. We consider SMS-EMOA, a well-established MOEA whose hypervolume-based environmental selection already maintains objective-space diversity. We use classical decision-space diversity mechanisms to break ties among candidates with minimum hypervolume contribution. Unlike previous theoretical studies that focus on increasing genotypic distance only among solutions with the same objective vector~\cite{ren2024multimodel} or eliminating genotypic duplicates~\cite{dang2026runtime},
    we investigate how preserving genotypic differences across the population, including among solutions with different objective vectors, promotes the formation of complementary parents for crossover and helps MOEAs cross local Pareto gaps in MMOPs. The main contributions are summarized below.
    \begin{enumerate}
        \item We construct an MMOP benchmark with local Pareto optima, named Jump$_k$COCZ$_l$ (Definition~\ref{def:problem_JCOCZ}), by combining the fitness-valley structure of Jump with the bi-objective trade-off structure of CountOnesCountZeros~\cite{LaumannsTEC04}. This allows us to study how decision-space diversity helps crossover escape local optima and thereby accelerate the search in MOEAs.
        
        \item We analyze upper bounds on the expected running time of SMS-EMOA on Jump$_k$COCZ$_l$, without and with a decision-space diversity mechanism. We consider three representative diversity mechanisms~\cite{dang2016escaping,dang2018diversity}: total Hamming distance maximization (THDM), convex hull maximization (CHM), and Hamming fitness sharing (HFS). Table~\ref{tab:runtime-summary} summarizes the results. For constant $k\ge2$, $l$, $\mu$, and $p_c$, these mechanisms reduce the upper bound from $O(n^k)$ to $O(n\log n+4^k)$ for THDM and HFS, and to $O(n^2+4^k)$ for CHM when $k>2$. We also analyze SMS-EMOA without crossover, and the comparison shows that the versions with and without crossover can be hardly separated without explicit diversity.
        
        \item We conduct experiments on Jump$_k$COCZ$_l$ and four well-known practical optimization problems (multi-objective 0-1 Knapsack, TSP, QAP, and NK-landscape problems) under realistic settings to complement the theoretical results and show the benefit of decision-space diversity.
    \end{enumerate}

     \begin{table}[t]
        \centering
        {\small
        \begin{tabular}{@{}l@{\hspace{4pt}}l@{}}
            \toprule
            Algorithm & Expected number of fitness evaluations \\
            \midrule
    
            SMS-EMOA
            & $O\bigl(\tfrac{A}{q}+\min\bigl\{
                  \tfrac{\mu n^k}{q},
                  \tfrac{\mu^2\sqrt{k}}{p_c}
                  \bigl(\tfrac{C\mu n^2}{qkN}\bigr)^k
              \bigr\}\bigr)$
              [Th.~\ref{thm:sms-crossover}] \\
    
            with THDM/HFS
            & $O\bigl(\tfrac{A}{q}
                  +\tfrac{(k+l)\mu^3n^2}{qN}
                  +\tfrac{\mu^2 4^k}{p_c}\bigr)$
              [Ths.~\ref{thm:sms-thd} and~\ref{thm:sms-hfs}] \\
    
            with CHM
            & $O\bigl(\tfrac{A+\mu n^2\log(\mu k)}{q}
                  +\tfrac{4^k}{p_c}\bigr)$,
              if $\mu k\leq N$ [Th.~\ref{thm:sms-chm}] \\
    
            without crossover
            & $O(A+\mu n^k)$ [Th.~\ref{thm:sms-no-crossover}] \\
            \bottomrule
        \end{tabular}\par}
        \caption{The expected numbers of fitness evaluations
    for SMS-EMOA and its variants to find the entire PF of
    Jump$_k$COCZ$_l$, where $n$ denotes the problem size, $k$ and $l$ ($2\le k \le n-l-k$) denote the parameters of the problem, $\mu$ is the population size,
    $p_c\in(0,1)$ is the crossover probability, $q=1-p_c$, $N=n-l$, and $A=\mu n\log(l^2N/k)$.
    All bounds hold for $\mu\geq l+1$ and $k=o(\sqrt{N})$.}
        \label{tab:runtime-summary}
    \end{table}

\section{Preliminaries}
    In this section, we first introduce the basic concept of MMOP and the proposed benchmark Jump$_k$COCZ$_l$. We then describe the considered algorithm SMS-EMOA and its variants equipped with three decision-space diversity mechanisms studied in this paper: THDM, CHM, and HFS.

\subsection{Multimodal Multi-Objective Optimization}

    Consider a MOP with solution space $\mathcal{X}$ and $m\geq 2$ objectives $f_1,\ldots,f_m$ to be maximized. For $\bmx,\bmy\in\mathcal{X}$, $\bmx$ dominates $\bmy$ if $f_i(\bmx)\geq f_i(\bmy)$ for all $i$ and the inequality is strict for at least one $i$. A solution $\bmx\in\mathcal{X}$ is globally Pareto optimal if no other solution in $\mathcal{X}$ dominates it. The global Pareto-optimal solutions form the Pareto set, and their objective vectors form the PF. Given a neighborhood $\mathcal{N}(\bmx)$, we call $\bmx$ a local Pareto-optimal solution if no solution in $\mathcal{N}(\bmx)$ dominates it but some solution in $\mathcal{X}$ does. For the binary benchmark studied here, $\mathcal{N}(\bmx)$ is the Hamming-1 neighborhood, consisting of all bit strings that differ from $\bmx$ in exactly one bit.

    An MOP is generally regarded as an MMOP if it contains at least one local Pareto-optimal solution or multiple equivalent Pareto-optimal solutions corresponding to the same point on the PF~\cite{liu2018multimodal,liu2020DeciDistanceMMOP}. The classical OneJumpZeroJump$_k$~\cite{doerr2021ojzj} benchmark has a fitness valley in each objective but no local Pareto-optimal solution under the Hamming-1 neighborhood. Moreover, for fixed $k$, its PF grows with $n$, and maintaining objective-space diversity may already preserve some genotypic diversity. To study how decision-space diversity helps crossover escape local Pareto optima even on a narrow front, we propose Jump$_k$COCZ$_l$ in Definition~\ref{def:problem_JCOCZ}, which contains local Pareto-optimal solutions and allows the PF to be narrow when $l$ is small relative to $n$.
  
    \begin{definition}\label{def:problem_JCOCZ} \textup{(Jump$_k$COCZ$_l$)}
        Let $N,l,k$ be positive integers with $2\leq k\leq N/2$, and let $n=N+l$. For an $n$-bit binary string $\bmx\in\{0,1\}^n$, $\bmx^{(N)}$ and $\bmx^{(l)}$ denote its first $N$ and last $l$ bits, respectively, and $|\cdot|_1$ and $|\cdot|_0$ count ones and zeros. The Jump$_k$COCZ$_l$ problem is to find binary strings which maximize the following two objectives
        \[
        f_1(\bm{x})=
        \begin{cases}
        \lvert\bm{x}^{(N)}\rvert_1+k+\lvert\bm{x}^{(l)}\rvert_1,
        &
        \begin{aligned}
        &\text{if } \lvert\bm{x}^{(N)}\rvert_1\le N-k\\[-1mm]
        &\text{or } \lvert\bm{x}^{(N)}\rvert_1=N,
        \end{aligned}
        \\
        \lvert\bm{x}^{(N)}\rvert_1-k+\lvert\bm{x}^{(l)}\rvert_1,
        & \text{otherwise},
        \end{cases}
        \]
        \[
        f_2(\bm{x})=
        \begin{cases}
        \lvert\bm{x}^{(N)}\rvert_1+k+\lvert\bm{x}^{(l)}\rvert_0,
        &
        \begin{aligned}
        &\text{if } \lvert\bm{x}^{(N)}\rvert_1\le N-k\\[-1mm]
        &\text{or } \lvert\bm{x}^{(N)}\rvert_1=N,
        \end{aligned}
        \\
        \lvert\bm{x}^{(N)}\rvert_1-k+\lvert\bm{x}^{(l)}\rvert_0,
        & \text{otherwise}.
        \end{cases}
        \]
    \end{definition}

    \begin{figure}[!t]
        \centering
        \includegraphics[width=\columnwidth]{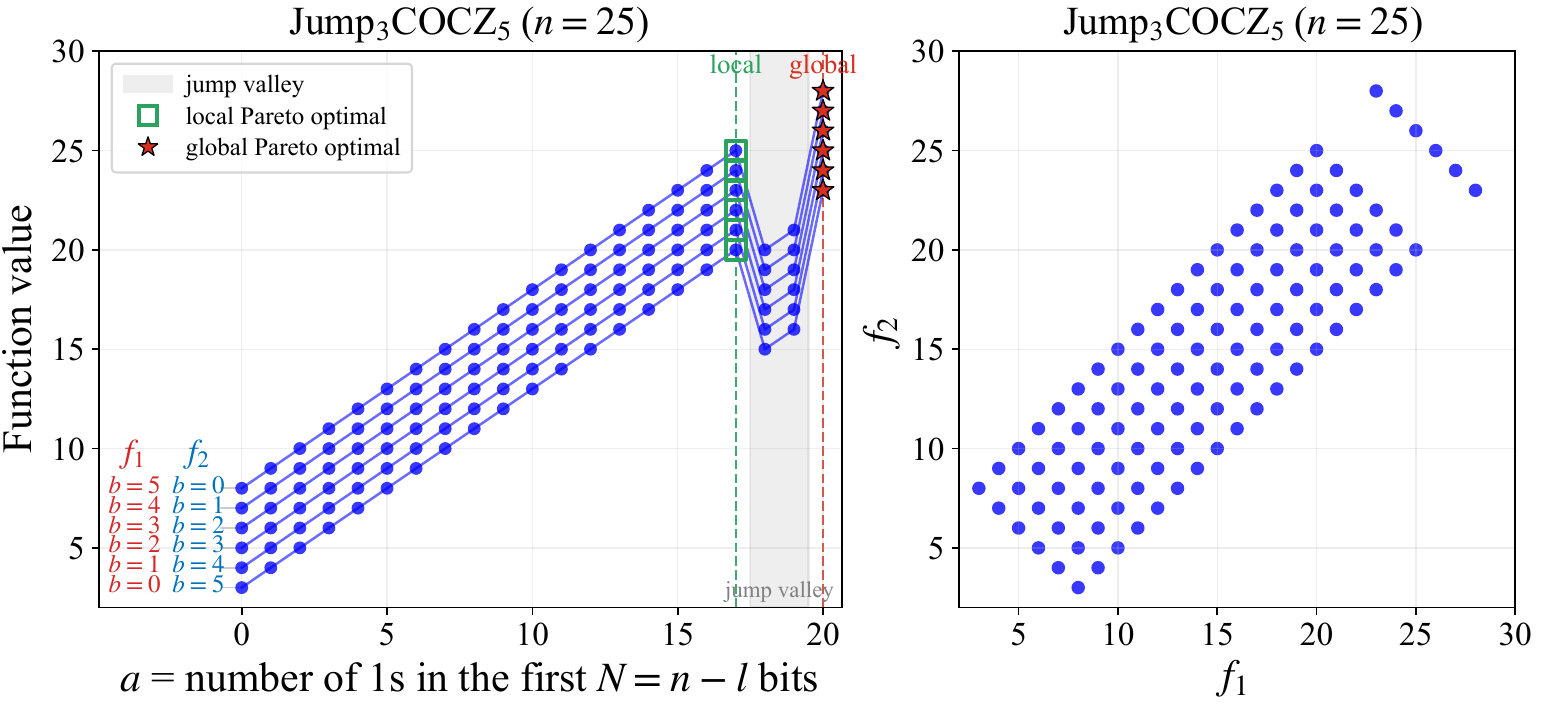}
        \caption{
            Illustration of Jump$_k$COCZ$_l$.
            The left figure shows its function-value landscape, where $a$ and $b$ denote the numbers of 1-bits in the first $N=n-l$ bits and the last $l$ bits, respectively. Each line represents $f_1$ for a fixed $b=j$, or equivalently $f_2$ for $b=l-j$, where $j\in\{0,1,\ldots,l\}$. The right figure shows the objective space.
        }
        \label{fig:jumpkCOCZ}
    \end{figure}

    The first $N$ bits follow the Jump$_k$ structure in both objectives, while the last $l$ bits form a COCZ component: $f_1$ rewards 1-bits and $f_2$ rewards 0-bits in this part. Consequently, the two objectives have a common local optimum with respect to the prefix at $\lvert\bmx^{(N)}\rvert_1=N-k$ and a common global optimum at $\lvert\bmx^{(N)}\rvert_1=N$. Moving directly from the former to the latter requires crossing a fitness valley and typically flipping the remaining $k$ 0-bits simultaneously. As illustrated in Figure~\ref{fig:jumpkCOCZ}, these two regions are separated by a fitness valley, and their corresponding objective vectors form the local and global Pareto fronts, respectively.
    
    \begin{lemma}\label{thm:pareto_structure_JCOCZ}
        The global Pareto set and Pareto front of Jump$_k$COCZ$_l$ are
        $
        S^*=
        \left\{
        \bmx\in\{0,1\}^n
        \mid
        \left|\bmx^{(N)}\right|_1=N
        \right\}
        $
        and
        $
        F^*=
        \left\{
        \bigl(N+k+b,\;N+k+l-b\bigr)
        \mid b\in[0..l]
        \right\},
        $
        respectively. Its local Pareto set and local Pareto front are
        $
        S^{\mathrm{loc}}=
        \left\{
        \bmx\in\{0,1\}^n
        \mid
        \left|\bmx^{(N)}\right|_1=N-k
        \right\}
        $
        and
        $
        F^{\mathrm{loc}}=
        \left\{
        \bigl(N+b,\;N+l-b\bigr)
        \mid b\in[0..l]
        \right\},
        $
        respectively.
    \end{lemma}

    As shown in Lemma~\ref{thm:pareto_structure_JCOCZ}, both $F^*$ and $F^{\mathrm{loc}}$ contain $l+1$ objective vectors, whereas $S^*$ and $S^{\mathrm{loc}}$ contain $2^l$ and $\binom{N}{k}\cdot 2^l$ solutions, respectively. Each global objective vector indexed by $b$ corresponds to $\binom{l}{b}$ equivalent Pareto-optimal solutions, while each local objective vector indexed by $b$ corresponds to $\binom{N}{k}\binom{l}{b}$ equivalent local Pareto-optimal solutions.

\subsection{SMS-EMOA with Decision-Space Diversity}   \label{sec:diversity-mechanisms}

    SMS-EMOA~\cite{beume2007sms} is a steady-state MOEA based on non-dominated sorting and hypervolume contribution. It maintains a population $P$ of size $\mu$. For the binary benchmark studied here, a parent $\bmx$ is selected uniformly at random from $P$ in each iteration. With probability $p_c$, a second parent is selected independently and uniformly from $P$, and uniform crossover produces $\bmx'$ by choosing each bit independently from either parent with equal probability. Otherwise, $\bmx'$ is a copy of $\bmx$. Bitwise mutation then flips each bit of $\bmx'$ independently with probability $1/n$ to generate the offspring $\bmx''$. The offspring is inserted into $P$, and the resulting population $Q$ of size $\mu+1$ is partitioned into non-dominated fronts $R_1,\ldots,R_v$. To restore the population size, SMS-EMOA removes one individual from the last front $R_v$. For a reference point $\bmr$, let $\Delta_{\bmr}(\bmx,R_v)$ denote the hypervolume contribution of $\bmx\in R_v$. The candidates for deletion are
    $
        Z_{\min}
        =\{\bmx\in R_v\mid\Delta_{\bmr}(\bmx,R_v)=\Delta_{\min}\},
    $
    where $\Delta_{\min}=\min_{\bmx\in R_v}\Delta_{\bmr}(\bmx,R_v)$. Standard SMS-EMOA removes one individual from $Z_{\min}$ uniformly at random.

    In this work, we study a variant of SMS-EMOA that uses decision-space diversity to break ties in $Z_{\min}$, as shown in Algorithm~\ref{alg:sms-emoa}. If $|Z_{\min}|=1$, the unique candidate is removed. Otherwise, the variant removes a candidate $\bmy\in Z_{\min}$ whose deletion maximizes $D(Q\setminus\{\bmy\})$, where $D$ measures the diversity of the entire remaining population. If several candidates yield the same maximum, one is removed uniformly at random. We focus on SMS-EMOA because it is common in runtime studies and its single-offspring update allows us to track how each deletion affects decision-space diversity. We leave the analysis of multi-offspring updates to future work, as this would require tracking, for example, the genotypic distances among surviving solutions within and across crowding-distance groups in NSGA-II.

    \begin{algorithm}[t]
        \caption{SMS-EMOA with Decision-Space Diversity}
        \label{alg:sms-emoa}
        \textbf{Input}: population size $\mu$, crossover probability $p_c$, diversity measure $D(\cdot)$
        \begin{algorithmic}[1]
            \STATE $P\leftarrow \mu$ solutions uniformly and randomly selected from $\{0,\! 1\}^{\!n}$ with replacement;
            \WHILE{the termination criterion is not met}
                \STATE Select a solution $\bmx$ from $P$ uniformly at random;
                \STATE Sample $u$ from uniform distribution over $[0,1]$;
                \IF{$u<p_c$}
                    \STATE Select $\bmy\in P$ uniformly at random;
                    \STATE Apply uniform crossover to $\bmx$ and $\bmy$ to
                    generate $\bmx'$
                \ELSE
                    \STATE $\bmx'\leftarrow\bmx$
                \ENDIF
                \STATE Apply bit-wise mutation to $\bmx'$ to generate $\bmx''$;
                \STATE $Q\leftarrow P\cup\{\bmx''\}$;
                \STATE Partition $Q$ into non-dominated fronts
                $R_1,\ldots,R_v$;
                \STATE $Z_{\min}\leftarrow
                \arg\min_{\bmx\in R_v}\Delta_{\bmr}(\bmx,R_v)$; \label{alg:tie-condition}
                \IF{$\lvert Z_{\min}\rvert=1$}
                    \STATE Let $\bmz$ be the unique solution in $Z_{\min}$
                \ELSE
                    \STATE Select
                    $\bmz\in
                    \arg\max_{\bmy\in Z_{\min}}
                    D(Q\setminus\{\bmy\})$     \label{alg:D}
                \ENDIF
                \STATE $P\leftarrow Q\setminus\{\bmz\}$
            \ENDWHILE
            \RETURN $P$
        \end{algorithmic}
    \end{algorithm}

    Following prior studies on genotypic diversity in single-objective EAs~\cite{dang2016escaping,dang2018diversity}, we consider three mechanisms (THDM, CHM, and HFS) to favor larger genotypic differences within the remaining population. Each mechanism defines a diversity measure $D(R)$ for a population $R$, denoted by $D_{\mathrm{THDM}}$, $D_{\mathrm{CHM}}$, and $D_{\mathrm{HFS}}$, respectively.

    \paragraph{Total Hamming Distance Maximization}
    THDM aims to maximize the total Hamming distance among individuals in a population $R$. Its diversity measure is
    $
        D_{\mathrm{THDM}}(R)
        =\sum_{\bmx\in R}\sum_{\bmy\in R}H(\bmx,\bmy),
    $
    where $H(\bmx,\bmy)$ is the number of bit positions at which $\bmx$ and $\bmy$ differ.

    \paragraph{Convex Hull Maximization}
    CHM aims to maximize the size of the population's convex hull. For binary solutions, this size is determined by the number of bit positions at which both $0$ and $1$ occur in the population. The diversity measure counts these positions,
    $
        D_{\mathrm{CHM}}(R)
        =\sum_{i=1}^{n}
        \bigl[\exists\,\bmx,\bmy\in R:\ x_i=0\wedge y_i=1\bigr],
    $
    where $[\cdot]$ denotes the indicator function.

    \paragraph{Hamming Fitness Sharing}
    HFS aims to penalize individuals in crowded regions of the decision space. Given a sharing radius $\sigma>0$, we define the sharing function as
    $
        \operatorname{sh}(\bmx,\bmy)
        =\max\{0,1-H(\bmx,\bmy)/\sigma\}.
    $
    The diversity measure is
    $
        D_{\mathrm{HFS}}(R)
        =\sum_{\bmx\in R}\sum_{\bmy\in R}
        \bigl(1-\operatorname{sh}(\bmx,\bmy)\bigr).
    $
    Thus, two individuals contribute less to diversity when their Hamming distance is below $\sigma$ and contribute $1$ once it reaches $\sigma$.

\section{Running Time Analysis}
    This section investigates the effect of decision-space diversity on the expected running time of SMS-EMOA with crossover on Jump$_k$COCZ$_l$. Note that the running time of an MOEA is usually measured by the number of fitness evaluations, which is often the most time-consuming step in the evolutionary process. We first analyze SMS-EMOA with crossover, both without (Theorem~\ref{thm:sms-crossover}) and with a decision-space diversity mechanism (Theorems~\ref{thm:sms-thd}--\ref{thm:sms-hfs}). The mutation-only variant is considered at the end of the section (Theorem~\ref{thm:sms-no-crossover}). We present the main proof ideas in this section and provide the detailed proofs in Appendix~\ref{sm:proofs}.

\subsection{SMS-EMOA}
    We give an upper bound on the expected running time of SMS-EMOA with crossover but without an explicit decision-space diversity mechanism in Theorem~\ref{thm:sms-crossover}. 

    \begin{theorem} \label{thm:sms-crossover}
        For SMS-EMOA with crossover probability $p_c\in(0,1)$ solving Jump$_k$COCZ$_l$ with $k=o(\sqrt{n-l})$, if using a population size $\mu\ge l+1$, then the expected number of fitness evaluations for finding the whole Pareto front is
        $
            O(
            \frac{\mu n}{1-p_c}
            \log\frac{l^2(n-l)}{k}
            +
            \min\{
                \frac{\mu n^k}{1-p_c},
                \;
                \frac{\mu^2\sqrt{k}}{p_c}
                \left(
                    \frac{C\mu n^2}
                    {(1-p_c)k(n-l)}
                \right)^k
            \}
            ).
        $
    \end{theorem}

    \paragraph{Proof sketch.}
    We divide the optimization procedure into four phases:
    1) to find the first local Pareto-optimal solution
    $\bmx_{\mathrm{loc}}\in S^{\mathrm{loc}}
    =\{\bmx\in\{0,1\}^n\mid |\bmx^{(N)}|_1=N-k\}$,
    whose objective vector satisfies
    $\bm f(\bmx_{\mathrm{loc}})\in F^{\mathrm{loc}}
    =\{(N+b,N+l-b)\mid b\in[0..l]\}$;
    2) to find solutions corresponding to all objective vectors in
    $F^{\mathrm{loc}}$ and obtain population $P\subseteq S^{\mathrm{loc}}$, 
    before any objective vector in
    $F^*=\{(N+k+b,N+k+l-b)\mid b\in[0..l]\}$
    is found;
    3) to find the first global Pareto-optimal solution
    $\bmx^*\in S^*
    =\{\bmx\in\{0,1\}^n\mid |\bmx^{(N)}|_1=N\}$,
    whose objective vector satisfies $\bm f(\bmx^*)\in F^*$; and
    4) to cover $F^*$, where each objective vector is preserved by Lemma~\ref{lem:global-vector-preservation}.

    In Phase~1, the algorithm searches for a solution $\bmx$ satisfying $\lvert\bmx^{(N)}\rvert_1=N-k$. Before this level is reached, increasing the number of 1-bits in the first $N$ positions is analogous to optimizing OneMax up to level $N-k$. For an upper bound, it suffices to consider only iterations in which crossover is not applied, which occur with probability $1-p_c$. Applying the fitness-level method~\cite{Wegener2002,sudholt2011general} to these iterations yields an expected running time of $O(\frac{\mu n}{1-p_c}\log\frac{N}{k}).$

    In Phase~2, suppose that the first local Pareto-optimal solution found contains $b$ 1-bits among its last $l$ positions. While keeping the first $N$ bits unchanged, flipping a 0-bit to 1 successively discovers the objective vectors $\{(N+r, N+l-r)\mid r\in[b+1..l]\}$, whereas flipping a 1-bit to 0 discovers $\{(N+r, N+l-r)\mid r\in[0..b-1]\}$. Applying the fitness-level method in both directions, the expected running time to cover the entire local Pareto front is $(1/(1-p_c)) \cdot (\sum_{i=1}^{l-b}\frac{e\mu n}{i} + \sum_{i=1}^{b}\frac{e\mu n}{i}) \le (1/(1-p_c)) \cdot 2e\mu n\sum_{i=1}^{l}\frac{1}{i} = O(\frac{\mu n}{1-p_c}\log l).$
    Let $q\ge l+1$ denote the number of local Pareto-optimal solutions. In a mutation-only iteration, selecting one and flipping no bit increases $q$ by one with probability at least $(1-p_c)q/(4\mu)$. Thus, filling the population with local Pareto-optimal solutions (i.e., $P\subseteq S^{\mathrm{loc}}$) requires an additional expected time of
    $
    O(\frac{\mu}{1-p_c}\log\frac{\mu}{l+1}).
    $

    Next, we consider Phase~3. Since $\mu\ge l+1$, after the local Pareto front has been covered, the population contains at least one solution for each objective vector on this front. Let $\bmx$ and $\bmy$ be two local Pareto-optimal solutions with different objective vectors, and suppose that $H(\bmx^{(N)},\bmy^{(N)})=2j$. Since each of them contains exactly $k$ 0-bits in the first $N$ positions, they share $(k-j)$ 0-bit positions and $(N-k-j)$ 1-bit positions. For $j<k$, a neutral two-bit mutation can flip one shared 0-bit and one shared 1-bit of $\bmy$, preserving its objective vector while increasing the Hamming distance from $\bmx$ by two.
    By repeatedly applying the above mutation step, the Hamming distance between the first $N$ bits of the two solutions can be increased to $2k$, after which crossover can combine their complementary 1-bits to produce a global Pareto-optimal solution. Lemma~\ref{lem:successful_sequence} gives a lower bound on the probability of completing this sequence of mutation and crossover events. Therefore, the expected running time of this crossover-based path is
    $
    O(
    \frac{\mu^2\sqrt{k}}{p_c}
    (
    \frac{C\mu n^2}{(1-p_c)kN}
    )^k
    ).
    $
    Alternatively, a global Pareto-optimal solution can be created by directly flipping the $k$ prefix 0-bits of a local Pareto-optimal solution, which takes expected running time $O\big(\frac{\mu n^k}{1-p_c}\big)$. Therefore, the expected running time of Phase~3 is
    $
    O(
    \min\{
    \frac{\mu n^k}{1-p_c},
    \frac{\mu^2\sqrt{k}}{p_c}
    (
    \frac{C\mu n^2}{(1-p_c)kN}
    )^k
    \}
    ).
    $

    In Phase~4, after the first global Pareto-optimal solution has been found, the remaining objective vectors on the global Pareto front can be discovered by flipping one bit at a time in the last $l$ positions. The same fitness-level argument as in Phase~2 gives an expected running time of
    $
    O(
    \frac{\mu n}{1-p_c}\log l
    ).
    $
    Combining the bounds for the four phases proves Theorem~\ref{thm:sms-crossover}.

    \begin{lemma}   \label{lem:global-vector-preservation}
        For SMS-EMOA solving Jump$_k$COCZ$_l$, if $\mu\ge l+1$, then every objective vector $\bm f^*\in F^*$, once found, is preserved throughout the subsequent optimization process.
    \end{lemma}

    \begin{lemma}   \label{lem:successful_sequence}
        Suppose that the population $P\subseteq S^{\mathrm{loc}}$ contains two local Pareto-optimal solutions $\bmx$ and $\bmy$ satisfying
        $
        H(\bmx^{(N)},\bmy^{(N)})=2j
        $
        for $0\le j<k$. The probability that the algorithm successively increases their Hamming distance in the first $N$ positions from $2j$ to $2k$ through $(k-j)$ successful neutral mutation steps and then creates a global Pareto-optimal solution by crossover is at least
        $
        \frac{p_c}{e\mu^2 4^k}
        \prod_{r=j}^{k-1}
        \frac{(1-p_c)(k-r)(N-k-r)}{3e\mu n^2}.
        $
        In particular, considering the most conservative case $j=0$, this probability is
        $
        \Omega(
        \frac{p_c\sqrt{k}}{\mu^{k+2}}
        (
        \frac{(1-p_c)kN}{C n^2}
        )^k
        )
        $
        for constant $C>0$.
    \end{lemma}

\subsection{SMS-EMOA with Decision-Space Diversity}

    In this subsection, we analyze the expected running time of SMS-EMOA equipped with the classical decision-space diversity mechanisms introduced in Section~\ref{sec:diversity-mechanisms}. The mechanism can promote genotypic differences within the population and is activated only when several individuals have exactly the same minimum hypervolume contribution. Note that hypervolume remains the primary basis for environmental selection, while decision-space diversity determines which tied candidate is removed. 

    \subsubsection{(1) Total Hamming Distance Maximization} \label{subsubsec:thd}

    Theorem~\ref{thm:sms-thd} establishes an upper bound on the expected number of fitness evaluations required by SMS-EMOA with the THDM tie-breaking rule to solve Jump$_k$COCZ$_l$. The proof differs from that of Theorem~\ref{thm:sms-crossover} only in the transition from the local to the global Pareto front. We use the refined phase decomposition in Definition~\ref{def:thd-phase-decomposition}, which splits the original Phase~3 into Phases~3 and~4. After the population has been filled with local Pareto-optimal solutions at the end of Phase~2, Phase~3 uses the THDM rule to obtain a complementary pair, i.e., $\bmx,\bmy\in P$ such that $H(\bmx^{(N)},\bmy^{(N)})=2k$.
    Such a pair allows uniform crossover to combine their 1-bits and generate a global Pareto-optimal solution in Phase~4. The expected number of fitness evaluations required to create this pair is bounded in Lemma~\ref{lem:thd-pair}, while the subsequent crossover step is analyzed in Lemma~\ref{lem:complementary-crossover}. The proofs for all remaining phases follow the corresponding arguments in Theorem~\ref{thm:sms-crossover}.

    \begin{theorem} \label{thm:sms-thd}
        For SMS-EMOA with crossover probability $p_c\in(0,1)$ and equipped with the THDM tie-breaking rule on Jump$_k$COCZ$_l$ with $k=o(\sqrt{n-l})$, if using a population size $\mu\ge l+1$, then the expected number of fitness evaluations for finding the whole Pareto front is
        $
        O( \frac{\mu n}{1-p_c} \log\frac{l^2(n-l)}{k}  
        +  
        \frac{(k+l) \mu^3 n^2}
            {(n-l)(1-p_c)}
        +    
        \frac{\mu^2 4^k}{p_c} ). 
        $
    \end{theorem}

    \begin{definition}[Optimization phases for the proof of Theorem~\ref{thm:sms-thd}]
        \label{def:thd-phase-decomposition}
        We divide the optimization procedure into five phases: 1) to find the first local Pareto-optimal solution; 2) to find all remaining objective vectors on the local Pareto front and fill the population with local Pareto-optimal solutions; 3) to find two local Pareto-optimal solutions whose first $N$ bits have Hamming distance $2k$; 4) to find the first objective vector on the global Pareto front; 5) to find the remaining objective vectors on the global Pareto front.
    \end{definition}

    \begin{lemma}   \label{lem:thd-pair}
        Under the THDM tie-breaking rule, starting from $P\subseteq S^{\mathrm{loc}}$ satisfying $\bm f(P)=F^{\mathrm{loc}}$,
        the expected number of fitness evaluations required to obtain $\bmx,\bmy\in P$ satisfying $H(\bmx^{(N)},\bmy^{(N)})=2k$ is
        $
        O(
        \frac{(k+l) \mu^3 n^2}
            {(n-l)(1-p_c)}
        ).
        $
    \end{lemma}

    \begin{lemma}   \label{lem:complementary-crossover}
        Given $P$ containing $\bmx,\bmy\in S^{\mathrm{loc}}$ with $H(\bmx^{(N)},\bmy^{(N)})=2k$, the probability of generating a solution in $S^*$ in the next iteration is at least $p_c/(e\mu^2 4^k)$.
    \end{lemma}

    The main idea for analyzing Phase~3, formalized in Lemma~\ref{lem:thd-pair}, is as follows. We use the prefix diversity $D^{(N)}(P)=\sum_{\bmx,\bmy\in P:\bmx\ne\bmy}H(\bmx^{(N)},\bmy^{(N)})$, where $H(\bmx^{(N)},\bmy^{(N)})=2\bigl(k-|I_0(\bmx)\cap I_0(\bmy)|\bigr)$ and $I_0(\bmx)=\{i\in[1..N]\mid x_i=0\}$, to measure progress towards a complementary pair. If no such pair exists, then $D^{(N)}(P)\le2(k-1)\mu(\mu-1)$, which motivates the potential $V(P)=\max\{2(k-1)\mu(\mu-1)+2-D^{(N)}(P),0\}$. By Lemma~\ref{lem:DP-expression}, increasing $D^{(N)}(P)$ corresponds to distributing the prefix 0-bit occurrences more evenly. Definition~\ref{def:balance-mutation} introduces beneficial flip pairs that improve this distribution while preserving the objective vector and suffix. Suppose that such a mutation generates $\bmy'$ from $\bmy$, and let $P'=(P\setminus\{\bmy\})\cup\{\bmy'\}$. Since their suffixes are identical, Lemma~\ref{lem:beneficial-mutation-progress} gives $D(P')-D(P)=D^{(N)}(P')-D^{(N)}(P)=4(m_i-m_j-1)>0$. Thus, deleting $\bmy'$ cannot maximize the total Hamming distance. If THDM deletes another candidate with minimum hypervolume contribution, the resulting population still has total Hamming distance at least $D(P')$, although part of the improvement may come from the last $l$ positions. Lemma~\ref{lem:beneficial-mutation-progress} further bounds the number and aggregate contribution of beneficial flip pairs in terms of $V(P)$. Lemma~\ref{lem:thd-pair} combines these bounds with the environmental-selection argument and analyzes the full diversity $D(P)=D^{(N)}(P)+D^{(l)}(P) \le2(k-1)\mu(\mu-1)+l\left\lfloor\mu^2/2\right\rfloor$. Using this bound and additive drift analysis~\cite{he2001drift}, Lemma~\ref{lem:thd-pair} derives the expected running time of Phase~3.
    
    \begin{lemma}
        \label{lem:DP-expression}
        Let $m_i=|\{\bmx\in P\mid x_i=0\}|$ be the number of individuals in population $P$ whose $i$-th bit is 0. 
        Then the total Hamming distance of the population is
        $\sum_{\bmx,\bmy\in P:\,\bmx\ne\bmy}
        H(\bmx,\bmy)
        =
        \sum_{i=1}^{n}2m_i(\mu-m_i).
        $
        Moreover, if the total number of 0-bits in the population is fixed, i.e., $\sum_{i=1}^{n}m_i=M$, then maximizing the total Hamming distance is equivalent to minimizing $\sum_{i=1}^{n}m_i^2$.
    \end{lemma}
    
    \begin{definition}[Beneficial flip pair]
        \label{def:balance-mutation}
        Let $P$ be the current population. For a parent $\bmy\in P$, an ordered pair of positions $(i,j)$ is called a beneficial flip pair with respect to $P$ if $i,j\in[1..N]$ satisfying $y_i=0, y_j=1, m_i\ge m_j+2$. 
    \end{definition}

    \begin{lemma}
        \label{lem:beneficial-mutation-progress}
        Let $P\subseteq S^{\mathrm{loc}}$ and $S=2(k-1)\mu(\mu-1)+2$. For $\bmy\in P$, let $\mathcal{B}(\bmy)$ be the set of its beneficial flip pairs. For $(i,j)\in\mathcal{B}(\bmy)$, let $\bmy'$ be obtained by flipping only $y_i$ and $y_j$, and let $P'=(P\setminus\{\bmy\})\cup\{\bmy'\}$.
        Then
        $
        D^{(N)}(P')-D^{(N)}(P)
        =
        4(m_i-m_j-1).
        $
        Moreover, if $D^{(N)}(P)<S$ and $N\ge2k^2$, then
        $
        \mathbb{E}_{\bmy\sim P}[|\mathcal{B}(\bmy)|]
        \ge
        \frac{N}{2\mu^2}\bigl(S-D^{(N)}(P)\bigr),
        $
        and
        $
        \mathbb{E}_{\bmy\sim P}
        \left[
            \sum_{(i,j)\in\mathcal{B}(\bmy)}
            4(m_i-m_j-1)
        \right]
        \ge
        \frac{2N}{\mu}\bigl(S-D^{(N)}(P)\bigr).
        $
    \end{lemma}

    \subsubsection{(2) Convex Hull Maximization} \label{subsubsec:chm}

    Theorem~\ref{thm:sms-chm} gives an upper bound on the expected number of fitness evaluations required by SMS-EMOA with the CHM tie-breaking rule to solve Jump$_k$COCZ$_l$. Its proof follows that of Theorem~\ref{thm:sms-thd}, with only Phases~3 and~4 modified for the CHM rule. Phase~3 maximizes $D_{\mathrm{CHM}}^{(N)}(P)$, which denotes the number of positions among the first $N$ bits at which both 0 and 1 occur in the population. Since every individual has exactly $k$ prefix 0-bits,
    $
    D_{\mathrm{CHM}}^{(N)}(P)\le\min\{\mu k,N\}.
    $
    To this end, we define the potential
    $
    V(P)=\mu k-D_{\mathrm{CHM}}^{(N)}(P)$.
    If $V(P)>0$,
    there are at least $V(P)$ 0-bit occurrences at positions shared by multiple individuals, while at least one position among the first $N$ bits contains only 1-bits. 
    For an individual $\bmy$ having a 0-bit at such a shared position $i$, flipping $y_i$ from 0 to 1 and a bit $y_j$ from 1 to 0 at a position $j$ containing only 1-bits preserves its objective vector and increases $D_{\mathrm{CHM}}^{(N)}(P)$ by at least one.
    Although CHM considers all $n$ bits, deleting any candidate in $Z_{\min}$ preserves $F^{\mathrm{loc}}$, so the contribution of the last $l$ bits remains $l$; hence, the prefix improvement is retained by CHM. Since each prescribed mutation occurs with probability at least $\frac{1-p_c}{e\mu n^2}$, the expected decrease of the potential satisfies
    $
    \mathbb{E}[V(P_t)-V(P_{t+1})\mid P_t=P]
    \ge
    \frac{1-p_c}{e\mu n^2}V(P).
    $
    Multiplicative drift~\cite{doerrmulti} therefore gives an expected running time of
    $
    O\!\left(\frac{\mu n^2\log(\mu k)}{1-p_c}\right)
    $
    for Phase~3. 
    Once $V(P)=0$, any two distinct individuals have Hamming distance $2k$ in their first $N$ bits. Thus, selecting two complementary parents has probability at least $\frac{\mu-1}{\mu}$, and the crossover argument of Lemma~\ref{lem:complementary-crossover} gives an expected running time of
    $
    O(4^k/p_c)
    $
    for Phase~4.

    \begin{theorem} \label{thm:sms-chm}
        For SMS-EMOA with crossover probability $p_c\in(0,1)$ and equipped with the CHM tie-breaking rule solving Jump$_k$COCZ$_l$ with $k=o(\sqrt{n-l})$, if using a population size $\mu \!\ge \! l+1$ and $\mu \! \le \! (n-l)/k$, then the expected number of fitness evaluations for finding the whole Pareto front is
        $
        O(
        \frac{\mu n}{1-p_c}\log\frac{l^2 (n-l)}{k}
        +
        \frac{\mu n^2 \log(\mu k)}{1-p_c}
        +
        \frac{4^k}{p_c}
        ).
        $
    \end{theorem}

    \subsubsection{(3) Hamming Fitness Sharing} \label{subsubsec:hfs}

    Theorem~\ref{thm:sms-hfs} gives an upper bound on the expected running time of SMS-EMOA with the HFS tie-breaking rule. The Phase~3 analysis follows the argument in Lemma~4.3 of~\cite{dang2016escaping}. Since the pairwise Hamming distances between local Pareto-optimal solutions are at most $2k+l$, the sharing function is not truncated and $D_{\mathrm{HFS}}(R)=D_{\mathrm{THDM}}(R)/\sigma$ when $\sigma\ge 2k+l$. Consequently, HFS and THDM make the same environmental-selection decisions, allowing the Phase~3 analysis of Theorem~\ref{thm:sms-thd} to apply directly; other values of $\sigma$ are left for future work.

    \begin{theorem} \label{thm:sms-hfs}
        For SMS-EMOA with crossover probability $p_c\in(0,1)$ and equipped with the HFS ($\sigma\ge 2k+l$) tie-breaking rule solving Jump$_k$COCZ$_l$ with $k=o(\sqrt{n-l})$, if using a population size $\mu\ge l+1$, then the expected number of fitness evaluations for finding the whole Pareto front is
        $
        O( \frac{\mu n}{1-p_c} \log\frac{l^2(n-l)}{k} 
        + 
        \frac{(k+l) \mu^3 n^2}
            {(n-l)(1-p_c)}
        +  
        \frac{\mu^2 4^k}{p_c} ). 
        $
    \end{theorem}

    Comparing Theorem~\ref{thm:sms-crossover} with Theorems~\ref{thm:sms-thd}--\ref{thm:sms-hfs} shows that the derived upper bounds with decision-space diversity no longer contain an $n^k$-type term. In particular, when $k$, $l$, $\mu$, and $p_c$ are constant, the upper bound without a diversity mechanism is $O(n^k)$, whereas those with THDM and HFS become $O(n\log n + 4^k)$, and that with CHM becomes $O(n^2 + 4^k)$.

\subsection{SMS-EMOA without Crossover}
    Theorem~\ref{thm:sms-no-crossover} gives the upper bound on the expected running time of SMS-EMOA without crossover on Jump$_k$COCZ$_l$. It shows that, without crossover, the transition from the local to the global Pareto front contributes the term $O(\mu n^k)$. In contrast, crossover provides an additional path that combines two sufficiently different local Pareto-optimal solutions. In particular, for fixed $\mu$ and $p_c\in(0,1)$, when $\sqrt{l}\ll k=o(\sqrt{n-l})$, the crossover-based path in Theorem~\ref{thm:sms-crossover} has an asymptotically smaller upper bound than the mutation-only path, illustrating the benefit of crossover.

    \begin{theorem}     \label{thm:sms-no-crossover}
        For SMS-EMOA without crossover solving Jump$_k$COCZ$_l$ with $k=o(\sqrt{n-l})$, if using a population size $\mu \ge l+1$, then the expected number of fitness evaluations for finding the whole Pareto front is $O(\mu n \log \frac{l^2 (n-l)}{k} + \mu n^k)$.
    \end{theorem}

\section{Experiments}
    The results in the previous sections suggest that decision-space diversity mechanisms can accelerate SMS-EMOA on Jump$_k$COCZ$_l$. Since we derive only upper bounds on the expected running time, we conduct experiments on Jump$_k$COCZ$_l$ to complement the theoretical results. Lastly, we evaluate these mechanisms on four practical multi-objective optimization problems.

    \subsection{Experiments on Jump$_k$COCZ$_l$}

    We compare the original SMS-EMOA with three variants that use THDM, HFS, and CHM, respectively, on Jump$_k$COCZ$_l$. We choose $k=3$ to obtain a multi-bit jump and $l=5$ to obtain a narrow Pareto front with six objective vectors. With $k$ and $l$ fixed, we vary $n\in\{50,100,200,500\}$ to examine how runtime scales with problem size. We use the minimum population size for front coverage, i.e., $\mu=l+1=6$, which satisfies the CHM condition $\mu k\le n-l$, and set $\sigma=2k+l=11$ for HFS as suggested by Theorem~\ref{thm:sms-hfs}. Table~\ref{tab:exp_jumpcocz} reports the mean and standard deviation (SD) of the fitness evaluations needed to cover the entire Pareto front over 1,000 independent runs per algorithm and size. Consistent with the theoretical analysis, all three variants require fewer evaluations on average than the original SMS-EMOA. 

    \begin{table}[h]
        \centering
        {\small
        \setlength{\tabcolsep}{2pt}
        \begin{tabular*}{\columnwidth}{@{\extracolsep{\fill}}ccccc@{}}
            \toprule
            $n$ & SMS-EMOA & THDM & CHM & HFS \\
            \midrule
            50
            & 5.6e3 (3.5e3)
            & 1.4e3 (5.1e2)$^{\dagger}$
            & 1.5e3 (5.0e2)$^{\dagger}$
            & \textbf{1.4e3 (5.0e2)}$^{\dagger}$ \\
    
            100
            & 1.2e4 (8.1e3)
            & 2.4e3 (6.8e2)$^{\dagger}$
            & 2.4e3 (6.6e2)$^{\dagger}$
            & \textbf{2.4e3 (6.4e2)}$^{\dagger}$ \\
    
            200
            & 2.8e4 (1.8e4)
            & \textbf{4.3e3 (1.0e3)}$^{\dagger}$
            & 4.4e3 (1.1e3)$^{\dagger}$
            & 4.3e3 (1.1e3)$^{\dagger}$ \\
    
            500
            & 1.4e5 (1.2e5)
            & 1.1e4 (2.5e3)$^{\dagger}$
            & 1.1e4 (2.6e3)$^{\dagger}$
            & \textbf{1.0e4 (2.3e3)}$^{\dagger}$ \\
            \bottomrule
        \end{tabular*}\par}
        \caption{
            Fitness evaluations (mean and SD) for SMS-EMOA and its diversity variants on Jump$_k$COCZ$_l$. The lowest mean in each row is bold. $\dagger$ denotes a significant improvement over SMS-EMOA (Wilcoxon rank-sum test, $\alpha=0.05$).
        }
        \label{tab:exp_jumpcocz}
    \end{table}

    
    
    

    

\begin{table}[t]
        \centering
        {\small
        \setlength{\tabcolsep}{2pt}
        \begin{tabular*}{\columnwidth}{@{\extracolsep{\fill}}c|cccc@{}}
            \toprule
            Problem & SMS-EMOA & THDM & CHM & HFS \\
            \midrule
            KP-100
            & 0.55 (0.38) & 0.63 (0.38) & 0.49 (0.37)
            & \textbf{0.65 (0.43)} \\
    
            KP-200
            & 0.42 (0.29) & 0.41 (0.37) & \textbf{0.48 (0.37)}
            & 0.35 (0.32) \\
    
            KP-500
            & 0.33 (0.31) & 0.46 (0.32) & 0.37 (0.37)
            & \textbf{0.51 (0.35)} \\
    
            NK-100-10
            & 0.28 (0.27) & 0.47 (0.35) & 0.33 (0.33)
            & \textbf{0.58 (0.32)} \\
    
            NK-200-10
            & 0.30 (0.30) & 0.42 (0.30) & 0.37 (0.32)
            & \textbf{0.44 (0.35)} \\
    
            NK-500-10
            & \textbf{0.38 (0.33)} & 0.34 (0.25) & 0.36 (0.31)
            & 0.27 (0.25) \\
    
            TSP-100
            & 0.56 (0.33) & 0.58 (0.26) & 0.62 (0.27)
            & \textbf{0.77 (0.24)} \\
    
            TSP-200
            & 0.79 (0.15) & 0.77 (0.14) & 0.83 (0.14)
            & \textbf{0.94 (0.08)} \\
    
            TSP-500
            & 0.84 (0.11) & 0.86 (0.10) & 0.86 (0.10)
            & \textbf{0.94 (0.10)} \\
    
            QAP-100
            & 0.44 (0.36) & \textbf{0.61 (0.29)} & 0.53 (0.35)
            & 0.49 (0.33) \\
    
            QAP-200
            & 0.46 (0.31) & 0.47 (0.31) & 0.44 (0.29)
            & \textbf{0.53 (0.31)} \\
    
            QAP-500
            & 0.37 (0.31) & 0.55 (0.32) & \textbf{0.56 (0.31)}
            & 0.50 (0.32) \\
            \midrule
            \multicolumn{2}{@{}l}{vs.\ SMS-EMOA ($p$)}
            & $+\,(0.0013)$
            & $\mathord{\approx}\,(0.0808)$
            & $+\,(1.05\mathrm{e}{-6})$ \\
            \bottomrule
        \end{tabular*}\par}
        \caption{Normalized hypervolume (mean and SD) of SMS-EMOA and its
        variants over 30 independent runs. The highest mean in each row is
        bold. The last row compares each variant with SMS-EMOA over all
        360 paired problem-run results (Wilcoxon signed-rank test,
        $\alpha=0.05$). The symbols $+$ and $\approx$ denote significant
        improvement and no significant difference, respectively, with
        $p$-values in parentheses.}
        \label{tab:practical_exact}
    \end{table}

    \begin{table*}[h]
        \centering
        \resizebox{\textwidth}{!}{%
        \begin{tabular}{c|ccccccc}
            \toprule
            Problem
            & SMS-EMOA
            & ${\mathrm{THDM-e}}$
            & ${\mathrm{THDM-r}}$
            & ${\mathrm{CHM-e}}$
            & ${\mathrm{CHM-r}}$
            & ${\mathrm{HFS-e}}$
            & ${\mathrm{HFS-r}}$ \\
            \midrule
    
            KP-100
            & 0.55 (0.38)
            & 0.63 (0.38)
            & 0.88 (0.25)
            & 0.49 (0.37)
            & 0.54 (0.36)
            & 0.65 (0.43)
            & \textbf{0.90 (0.21)}$^{\dagger}$ \\
    
            KP-200
            & 0.42 (0.29)
            & 0.41 (0.37)
            & 0.68 (0.33)
            & 0.48 (0.37)
            & 0.61 (0.33)
            & 0.35 (0.32)
            & \textbf{0.69 (0.29)}$^{\dagger}$ \\
    
            KP-500
            & 0.33 (0.31)
            & 0.46 (0.32)
            & \textbf{0.68 (0.27)}
            & 0.37 (0.37)
            & 0.35 (0.33)
            & 0.51 (0.35)
            & 0.65 (0.35)$^{\dagger}$ \\
    
            NK-100-10
            & 0.28 (0.27)
            & 0.47 (0.35)
            & \textbf{0.79 (0.22)}
            & 0.33 (0.33)
            & 0.41 (0.31)
            & 0.58 (0.32)
            & 0.75 (0.25)$^{\dagger}$ \\
    
            NK-200-10
            & 0.30 (0.30)
            & 0.42 (0.30)
            & 0.59 (0.28)
            & 0.37 (0.32)
            & 0.43 (0.33)
            & 0.44 (0.35)
            & \textbf{0.85 (0.22)}$^{\dagger}$ \\
    
            NK-500-10
            & 0.38 (0.33)
            & 0.34 (0.25)
            & 0.18 (0.17)
            & 0.36 (0.31)
            & 0.47 (0.28)
            & 0.27 (0.25)
            & \textbf{0.99 (0.03)}$^{\dagger}$ \\
    
            TSP-100
            & 0.56 (0.33)
            & 0.58 (0.26)
            & 0.04 (0.11)
            & 0.62 (0.27)
            & 0.62 (0.26)
            & 0.77 (0.24)
            & \textbf{0.87 (0.18)}$^{\dagger}$ \\
    
            TSP-200
            & 0.79 (0.15)
            & 0.77 (0.14)
            & 0.00 (0.00)
            & 0.83 (0.14)
            & 0.77 (0.13)
            & \textbf{0.94 (0.08)}
            & 0.77 (0.14) \\
    
            TSP-500
            & 0.84 (0.11)
            & 0.86 (0.10)
            & 0.00 (0.00)
            & 0.86 (0.10)
            & 0.85 (0.09)
            & \textbf{0.94 (0.10)}
            & 0.55 (0.12)$^{\ddagger}$ \\
    
            QAP-100
            & 0.44 (0.36)
            & \textbf{0.61 (0.29)}
            & 0.57 (0.40)
            & 0.53 (0.35)
            & 0.27 (0.28)
            & 0.49 (0.33)
            & 0.58 (0.28) \\
    
            QAP-200
            & 0.46 (0.31)
            & 0.47 (0.31)
            & \textbf{0.66 (0.36)}
            & 0.44 (0.29)
            & 0.10 (0.16)
            & 0.53 (0.31)
            & 0.61 (0.33) \\
    
            QAP-500
            & 0.37 (0.31)
            & 0.55 (0.32)
            & \textbf{0.64 (0.33)}
            & 0.56 (0.31)
            & 0.35 (0.30)
            & 0.50 (0.32)
            & 0.58 (0.39) \\
    
            \midrule
            Overall vs.\ SMS-EMOA
            & \textit{Baseline}
            & $+\;(p=0.0013)$
            & $\approx\;(p=0.9566)$
            & $\approx\;(p=0.0808)$
            & $\approx\;(p=0.8614)$
            & $+\;(p=1.05\mathrm{e}{-6})$
            & $+\;(p=1.23\mathrm{e}{-20})$ \\
            \bottomrule
        \end{tabular}%
        }
        \caption{Normalized hypervolume (mean and standard deviation) over 30 independent runs. The suffixes ``-e'' and ``-r'' denote the exact-tie and range-tie rules, respectively. The highest mean in each row is in bold. For ${\mathrm{HFS-r}}$, $\dagger$ and $\ddagger$ indicate significantly better and significantly worse performance than SMS-EMOA, respectively (Wilcoxon signed-rank test, $\alpha=0.05$). The last row compares each variant with SMS-EMOA over all 360 paired problem-run results, where $+$, $-$, and $\approx$ denote significantly better, significantly worse, and no significant difference, respectively.}
        \label{tab:hv_results}
    \end{table*}

    \subsection{Experiments on Practical Problems}

    We test the diversity mechanisms on four practical multi-objective optimization problems: the 0/1 knapsack problem (KP), NK-landscape (NK, $K=10$), travelling salesman problem (TSP), and quadratic assignment problem (QAP). Each problem is instantiated at three sizes, $n\in\{100,200,500\}$. All algorithms use $\mu=100$, $p_c=1$, and a budget of $10^7$ fitness evaluations per run. Depending on the solution encoding, we use different crossover and mutation operators. For the binary-encoded KP and NK, we use uniform crossover and standard bitwise mutation. For the permutation-encoded TSP and QAP, we use order crossover and 2-opt mutation for TSP, and cycle crossover and 2-swap mutation for QAP, both with mutation probability $0.05$. Regarding decision-space diversity, THDM and HFS use the Hamming distance for all problems except TSP, for which we use the undirected edge distance $d_{\mathrm{edge}}(\bmx,\bmy)=n-|E(\bmx)\cap E(\bmy)|$, where $E(\bmx)$ is the set of undirected edges in tour $\bmx$. Since the appropriate HFS sharing radius is problem-dependent and difficult to determine in advance, we set $\sigma=\max\{0.1n,1\}$ to scale with problem size. For permutation encodings, we extend CHM by counting the number of positions at which at least two distinct elements occur in the population. We measure final hypervolume (HV), normalized within each instance, over 30 independent runs per algorithm and instance.

    As shown in Table~\ref{tab:practical_exact}, THDM, CHM, and HFS achieve higher mean normalized HV than the original SMS-EMOA on 9, 9, and 10 of the 12 instances, respectively. In the overall comparison, THDM and HFS significantly outperform SMS-EMOA, suggesting that avoiding excessive crowding in the decision space is effective. For CHM, the overall difference is not significant. This does not contradict our theory, since the guarantee for CHM is specific to Jump$_k$COCZ$_l$ and its parameter regime. For binary representations, one possible reason is that the CHM measure becomes saturated once both bit values occur at every position, after which it provides little further selection pressure.

    As it can be rare for two solutions to have equal HV contribution on some MOPs (e.g., continuous ones), we further investigate the effect of relaxing the tie condition. We refer to the original tie condition in Algorithm~\ref{alg:sms-emoa} as \emph{exact-tie}. Under the \emph{range-tie} rule, candidates in the last front are treated as tied if their HV contributions exceed the minimum by at most $(\Delta_{\max}-\Delta_{\min})/\mu$, where $\Delta_{\max}$ and $\Delta_{\min}$ are the largest and smallest HV contributions in that front. Table~\ref{tab:hv_results} reports the results under both tie conditions and shows that the variants often achieve higher HV under range-tie; in particular, HFS-range-tie performs best overall and significantly outperforms SMS-EMOA on seven of the twelve instances.

\section{Conclusion}

This work provides a theoretical study of the effectiveness of maintaining decision-space diversity in MOEAs. We introduced Jump$_k$COCZ$_l$, a multimodal multi-objective benchmark with multiple local and global Pareto-optimal solution sets, and analyzed SMS-EMOA using three decision-space diversity mechanisms (i.e., THDM, CHM, and HFS) as tie-breaking rules in environmental selection. For Jump$_k$COCZ$_l$, our running time results show that these mechanisms can preserve genotypically distant local Pareto-optimal solutions associated with different objective vectors, thereby enabling crossover to cross the local Pareto gap and reducing the dominant term in the upper bound from an $n^k$-type bound to $O(n\log n+4^k)$ with THDM or HFS and $O(n^2+4^k)$ with CHM. Experiments on Jump$_k$COCZ$_l$ confirm the acceleration, and those on four practical problems show that decision-space diversity generally improves solution quality. These results extend the theoretical understanding of decision-space diversity beyond duplicate solutions in the objective space. 

\section*{Acknowledgments}
This work was supported by the National Science and Technology Major Project (2022ZD0116600), the National Science Foundation of China (62276124), the Fundamental Research Funds for the Central Universities (14380020), the Fundamental and Interdisciplinary Disciplines Breakthrough Plan of the Ministry of Education of China (JYB2025XDXM118), and the “111 Center” (B26023). Chao Qian is the corresponding author.

\bibliography{reference}

\newpage
\appendix
\onecolumn

\section{Appendix: Proofs}  \label{sm:proofs}
\subsection{SMS-EMOA with Crossover}
In this subsection, we provide the detailed proof of Theorem~\ref{thm:sms-crossover}. We first prove two supporting lemmas: the first (Lemma~\ref{lem:global-vector-preservation}) shows that every objective vector on the global Pareto front, once found, is preserved, and the second (Lemma~\ref{lem:successful_sequence}) analyzes the probability of reaching the global Pareto front through a sequence of neutral mutations followed by crossover.
    \begin{proof}   [\textbf{Proof of Lemma~\ref{lem:global-vector-preservation}}]
        Let
        $
            \bm f^*
            =
            (N+k+b,N+k+l-b)
            \in F^*
        $
        be an objective vector that is represented in the current population. We show that it cannot disappear during environmental selection.
    
        Consider the temporary population
        $
            Q=P\cup\{\bmx''\}
        $
        and its non-dominated fronts
        $
            R_1,\ldots,R_v.
        $
        Since $\bm f^*$ is globally Pareto optimal, every solution corresponding to $\bm f^*$ belongs to the first front $R_1$. Hence, if $v\ge2$, it cannot be removed because SMS-EMOA removes a solution only from the last front $R_v$.
    
        It remains to consider the case $v=1$, where all $\mu+1$ solutions in $Q$ are mutually nondominated. For a solution
        $\bmx$, let
        $
            b(\bmx)=|\bmx^{(l)}|_1.
        $
        For each fixed value $b\in[0..l]$, all objective vectors corresponding to this value have the form
        $
            (g+b,g+l-b)
        $
        for some value $g$ determined by the first $N$ bits. Among these vectors, any one with a smaller value of $g$ is dominated by one with a larger value of $g$. Therefore, a nondominated front contains at most one distinct objective vector for each $b\in[0..l]$, and thus at most $l+1$ distinct objective vectors.
    
        Since
        $
            |Q|=\mu+1\ge l+2,
        $
        at least two solutions in $Q$ have the same objective vector. Such solutions have zero hypervolume contribution. If $\bm f^*$ is represented by more than one solution, deleting one of them does not remove $\bm f^*$ from the population. Otherwise, $\bm f^*$ is represented uniquely and has positive hypervolume contribution, whereas the duplicated solutions have zero contribution. Hence, the unique solution corresponding to $\bm f^*$ is not removed.
    
        Thus, every objective vector in $F^*$, once found, is preserved throughout the subsequent optimization process.
    \end{proof}

    \begin{proof}   [\textbf{Proof of Lemma~\ref{lem:successful_sequence}}] 
        Suppose that the Hamming distance between the first $N$ bits of the two local Pareto-optimal solutions is currently $2r$, where
        $
            j\le r<k.
        $
        Since both solutions contain exactly $k$ 0-bits in their first $N$ positions, they have $k-r$ common 0-bit positions and $N-k-r$ common 1-bit positions.
    
        The algorithm can increase their prefix Hamming distance from $2r$ to $2(r+1)$ by selecting $\bmy$ as the parent, not applying crossover, flipping one of the $k-r$ common 0-bits to 1 and one of the $N-k-r$ common 1-bits to 0, and keeping all other bits unchanged. The resulting offspring $\bmy'$ remains locally Pareto optimal, has the same objective vector as $\bmy$, and satisfies
        \[
            H(\bmx^{(N)},\bmy'^{(N)})
            =
            H(\bmx^{(N)},\bmy^{(N)})+2.
        \]
        The probability of generating such an offspring is at least
        \[
            \frac{1}{\mu}(1-p_c)
            \frac{(k-r)(N-k-r)}{n^2}
            \left(1-\frac1n\right)^{n-2}.
        \]
        It remains to ensure that both $\bmx$ and $\bmy'$ survive environmental selection. Let $z=|Z_{\min}|$. Since $Q$ contains $\mu+1$ local Pareto-optimal solutions but $F^{\mathrm{loc}}$ contains only $l+1$ distinct objective vectors, at least $\mu-l+1$ individuals belong to duplicated objective-vector classes and hence have zero hypervolume contribution. Thus, $z\ge\mu-l+1\ge2$, and $\bmy,\bmy'\in Z_{\min}$. If $\bmx\notin Z_{\min}$, then $\bmx$ is certainly retained and $\bmy'$ is retained with probability
        $
        1-1/z\ge1/2.
        $
        If $\bmx\in Z_{\min}$, then $\bmx$, $\bmy$, and $\bmy'$ are three distinct deletion candidates, and both $\bmx$ and $\bmy'$ are retained with probability
        $
            \frac{z-2}{z}\ge\frac13.
        $
        Hence, in all cases, the solutions $\bmx,\bmy'$ are retained with probability at least $1/3$. Therefore, using
        $
            (1-1/n)^{n-2}\ge1/e,
        $
        the probability that one iteration increases the Hamming distance of the retained pair from $2r$ to $2(r+1)$ is at least
        \[
            q_r
            \ge
            \frac{(1-p_c)(k-r)(N-k-r)}
            {3e\mu n^2}.
        \]

        After this successful distance-increasing step, we replace $\bmy$ by $\bmy'$ in the argument and repeat the same procedure. Hence, the probability of successively increasing the Hamming distance in the first $N$ positions from $2j$ to $2k$ is at least
        \[
            \prod_{r=j}^{k-1}q_r
            \ge
            \prod_{r=j}^{k-1}
            \frac{(1-p_c)(k-r)(N-k-r)}
            {3e\mu n^2}.
        \]
        After these $k-j$ successful steps for
        $
            r=j,\ldots,k-1
        $, the two retained solutions $\bmx$ and $\bmy$ satisfy
        \[
            H(\bmx^{(N)},\bmy^{(N)})=2k.
        \]
        Since both solutions contain exactly $k$ 0-bits in their first $N$ positions, their sets of 0-bit positions in the first $ N$ positions are disjoint. The algorithm can then select $\bmx$ and $\bmy$ as the two parents with probability at least $1/\mu^2$ and apply uniform crossover with probability $p_c$. At each of the $2k$ positions at which the parents differ in their first $N$ positions, crossover selects the 1-bit with probability $1/2$. Thus, the probability that crossover produces only 1-bits at all these $N$ positions is $2^{-2k}=4^{-k}$. Moreover, mutation leaves the first $N$ bits unchanged with probability at least
        $
            \left(1-\frac{1}{n}\right)^N
            \ge
            \left(1-\frac{1}{n}\right)^{n-1}
            \ge \frac{1}{e}.
        $
        Therefore, the probability of generating a global Pareto-optimal solution in this final crossover step is at least
        $
            \frac{p_c}{e\mu^2 4^k}.
        $
        Multiplying the probabilities of the $k-j$ distance-increasing steps and the final crossover step, the probability of completing the whole sequence is at least
        \[
            \frac{p_c}{e\mu^2 4^k}
            \prod_{r=j}^{k-1}
            \frac{(1-p_c)(k-r)(N-k-r)}
            {3e\mu n^2}.
        \]

        In particular, for the most conservative case $j=0$, this probability is
        \begin{equation}
            \begin{aligned}
                &\frac{p_c}{e\mu^2 4^k}
                \prod_{r=0}^{k-1}
                \frac{(1-p_c)(k-r)(N-k-r)}
                {3e\mu n^2}
                =
                \frac{p_c(1-p_c)^k}
                {e(3e)^k\mu^{k+2}4^k n^{2k}}
                \prod_{r=0}^{k-1}(k-r)(N-k-r).
            \end{aligned}
            \label{eq:phase3_lemma_result}
        \end{equation}
        Using
        $
            \prod_{r=0}^{k-1}(k-r)=k!
        $
        and
        $
            \prod_{r=0}^{k-1}(N-k-r)
            \ge (N-2k)^k,
        $
        Eq.~\ref{eq:phase3_lemma_result} is at least
        \[
            \frac{
                p_c(1-p_c)^k k!(N-2k)^k
            }{
                e(3e)^k\mu^{k+2}4^k n^{2k}
            }.
        \]
        By Stirling's formula, we can derive
        $
            k!
            =
            \Omega\!\left(
                \sqrt{k}\left(\frac{k}{e}\right)^k.
            \right)
        $
        Moreover, since $k=o(\sqrt{N})$, we can derive
        $
            (N-2k)^k
            =
            N^k
            \left(1-\frac{2k}{N}\right)^k
            =
            \Omega(N^k).
        $
        Combining these estimates, the probability is
        \[
            \Omega\!\left(
                \frac{p_c\sqrt{k}}{\mu^{k+2}}
                \left(
                    \frac{(1-p_c)kN}{C n^2}
                \right)^k
            \right)
        \]
        for some constant $C>0$.
    \end{proof}

    \begin{proof} [\textbf{Proof of Theorem~\ref{thm:sms-crossover}}]

        Let $N=n-l.$ We divide the optimization procedure into four phases:
        \begin{enumerate}[label=\textbf{Phase \arabic*:}, leftmargin=*]
            \item to find the first local Pareto-optimal solution
            $\bmx_{\mathrm{loc}}\in S^{\mathrm{loc}}
            =\{\bmx\in\{0,1\}^n\mid |\bmx^{(N)}|_1=N-k\}$,
            whose objective vector satisfies
            $\bm f(\bmx_{\mathrm{loc}})\in F^{\mathrm{loc}}
            =\{(N+b,N+l-b)\mid b\in[0..l]\}$;
            \item to find solutions corresponding to all objective vectors in
            $F^{\mathrm{loc}}$ and obtain population $P\subseteq S^{\mathrm{loc}}$, 
            before any objective vector in
            $F^*=\{(N+k+b,N+k+l-b)\mid b\in[0..l]\}$
            is found;
            \item to find the first global Pareto-optimal solution
            $\bmx^*\in S^*
            =\{\bmx\in\{0,1\}^n\mid |\bmx^{(N)}|_1=N\}$,
            whose objective vector satisfies $\bm f(\bmx^*)\in F^*$;
            \item to cover $F^*$, where each objective vector is preserved by Lemma~\ref{lem:global-vector-preservation}.
        \end{enumerate}


        We first analyze \textbf{Phase 1}. In fact, in this phase, it can find either a local Pareto-optimal solution $\bmx$ with $|\bmx^{(N)}|_1=N-k$ or a global Pareto-optimal solution with $|\bmx^{(N)}|_1=N$. If the latter is found first, the process can proceed directly to Phase~4.

        For a solution $\bmx$, let $a(\bmx)=|\bmx^{(N)}|_1$ and define the common contribution of the first $N$ bits to both objectives as
        \[
            g(\bmx)
            =
            \begin{cases}
                a(\bmx)+k,
                & a(\bmx)\le N-k
                \text{ or }a(\bmx)=N,\\
                a(\bmx)-k,
                & N-k<a(\bmx)<N.
            \end{cases}
        \]
        The objective vector of $\bmx$ can then be written as
        $
            \bm f(\bmx)
            =
            \left(
                g(\bmx)+|\bmx^{(l)}|_1,
                g(\bmx)+|\bmx^{(l)}|_0
            \right).
        $
        We track the largest common prefix contribution in the population,
        $
            G(P)=\max_{\bmx\in P}g(\bmx).
        $
        This value cannot decrease during environmental selection. To see this, consider an individual $\bmx\in P$ with $g(\bmx)=G(P)$. If another individual dominates $\bmx$, summing the two objective inequalities implies that its value of $g$ is at least $G(P)$ and hence equal to $G(P)$. The two objective inequalities must then both be equalities, so the two individuals have the same objective vector. Thus, an objective vector attaining $G(P)$ is nondominated. If there are several solutions with this objective vector, deleting one of them preserves $G(P)$. Otherwise, when all solutions are nondominated, the temporary population contains at most $l+1$ distinct objective vectors but has size $\mu+1\ge l+2$, so another objective vector is duplicated and has zero hypervolume contribution. Consequently, the uniquely represented objective vector attaining $G(P)$ is not removed. Hence, the maximum value $G(P)$ is preserved.
        
        Let $\bmx\in P$ satisfy $g(\bmx)=G(P)$. We first consider the case $a(\bmx)<N-k$. If $\bmx$ is selected as the parent, crossover is not applied, and mutation flips exactly one of the $N-a(\bmx)$ prefix 0-bits while leaving all other bits unchanged, then an offspring $\bmy$ with $a(\bmy)=a(\bmx)+1$ is created. Its common prefix contribution increases by one, i.e., $g(\bmy)=g(\bmx)+1$, and hence $\bmy$ strictly improves both objectives while preserving the suffix. The probability of this event is at least
        \[
            \frac{1}{\mu}\cdot(1-p_c)\cdot
            \frac{N-a(\bmx)}{n}
            \left(1-\frac{1}{n}\right)^{n-1}
            \ge
            \frac{(1-p_c)(N-a(\bmx))}{e\mu n}.
        \]
        Applying the fitness-level method to the levels before $N-k$ gives an expected running time of at most
        \[
            \sum_{i=0}^{N-k-1}
            \frac{e\mu n}{(1-p_c)(N-i)}
            =
            \frac{e\mu n}{1-p_c}
            \sum_{j=k+1}^{N}\frac{1}{j}
            =
            O\!\left(
                \frac{\mu n}{1-p_c}
                \log\frac{N}{k}
            \right)
        \]
        for reaching a solution with $|\bmx^{(N)}|_1=N-k$.
        
        It remains to consider the case in which an individual attaining $G(P)$ lies in the jump valley, i.e., $N-k<a(\bmx)<N$. Flipping one of its remaining prefix 0-bits to 1, while leaving all other bits unchanged, also increases $g(\bmx)$ and both objective values. Hence, the algorithm can successively increase $a(\bmx)$ until it reaches $N$ and a global Pareto-optimal solution is obtained. Since such a valley solution has at most $k-1$ prefix 0-bits, the corresponding expected running time is at most
        \[
            \frac{e\mu n}{1-p_c}
            \sum_{j=1}^{k-1}\frac{1}{j}
            =
            O\!\left(
                \frac{\mu n}{1-p_c}\log k
            \right).
        \]
        Since $k=o(\sqrt{N})$, we have $k\le\sqrt{N}$ for sufficiently large $N$. Hence, $k^2\le N$, which implies
        $
        k\le N/k
        $
        and therefore
        $
        \log k\le\log(N/k).
        $
        Therefore, regardless of whether the search reaches the local Pareto front or moves through the jump valley to the global Pareto front, Phase~1 requires at most
        $
            O\!\left(
                \frac{\mu n}{1-p_c}
                \log\frac{N}{k}
            \right)
        $
        expected fitness evaluations. Since $N=n-l$, this becomes
        $
            O\!\left(
                \frac{\mu n}{1-p_c}
                \log\frac{n-l}{k}
            \right).
        $
        
        If a global Pareto-optimal solution is found first, the process proceeds directly to Phase~4; otherwise, the first local Pareto-optimal solution has been found, and the process continues with Phase~2.

        Then, we consider \textbf{Phase~2}. We first show that, before any global Pareto-optimal solution is found, every represented objective vector in $F^{\mathrm{loc}}$ is preserved. Consider a represented vector 
        $
        \bm f^{\mathrm{loc}}=(N+b,N+l-b)\in F^{\mathrm{loc}}.
        $
        No solution outside $S^*$ can dominate this vector, because the common contribution of the first $N$ bits to both objectives is at most $N$, and equality is attained by local Pareto-optimal solutions. Hence, every solution corresponding to $\bm f^{\mathrm{loc}}$ belongs to the first nondominated front. If the temporary population contains more than one nondominated front, such a solution cannot be removed. It remains to consider the case where all $\mu+1$ solutions are nondominated. For each fixed number $b\in[0..l]$ of suffix 1-bits, at most one distinct objective vector can be nondominated, since among vectors with the same $b$, the one with the larger common prefix contribution dominates the others. Thus, there are at most $l+1$ distinct objective vectors. Since $\mu+1\ge l+2$, at least one objective vector is duplicated and has zero hypervolume contribution. If $\bm f^{\mathrm{loc}}$ is duplicated, deleting one copy preserves it; otherwise, its unique representative has positive hypervolume contribution and cannot be removed while a duplicated vector with zero contribution exists. Therefore, every objective vector in $F^{\mathrm{loc}}$, once found, is preserved until a global Pareto-optimal solution is generated.
        
        After the first local Pareto-optimal solution has been found, suppose that its last $l$ bits contain $b$ 1-bits, so its objective vector is $(N+b,N+l-b)$. To find a neighboring objective vector on the local Pareto front, it is sufficient to select a corresponding local Pareto-optimal solution, not apply crossover, flip exactly one bit among the last $l$ positions, and leave all other bits unchanged. If the current solution has $b$ suffix 1-bits, flipping one of its $l-b$ suffix 0-bits generates the vector $(N+b+1,N+l-b-1)$, whereas flipping one of its $b$ suffix 1-bits generates $(N+b-1,N+l-b+1)$. The probability of increasing $b$ by one is at least
        \[
        \frac{1}{\mu}\cdot (1-p_c)\cdot \frac{l-b}{n}\left(1-\frac{1}{n}\right)^{n-1}
        \ge
        \frac{(1-p_c)(l-b)}{e\mu n},
        \]
        and the probability of decreasing $b$ by one is at least
        \[
        \frac{1}{\mu}\cdot (1-p_c)\cdot \frac{b}{n}\left(1-\frac{1}{n}\right)^{n-1}
        \ge
        \frac{(1-p_c)b}{e\mu n}.
        \]
        Since every discovered objective vector in $F^{\mathrm{loc}}$ is preserved, the objective vectors can be found successively in both directions from the initially discovered value $b$. Hence, by the fitness-level method, starting from the first found value $b$, the expected running time to discover all larger values of $b$ is bounded by
        \[
        \sum_{r=b}^{l-1}\frac{e\mu n}{(1-p_c)(l-r)}
        =
        \sum_{i=1}^{l-b}\frac{e\mu n}{(1-p_c)i},
        \]
        and the expected running time to discover all smaller values of $b$ is bounded by
        \[
        \sum_{r=1}^{b}\frac{e\mu n}{(1-p_c)r}
        =
        \sum_{i=1}^{b}\frac{e\mu n}{(1-p_c)i}.
        \]
        Consequently, the expected running time to discover all objective vectors $\{(n-l+b,n-l+l-b)\mid b\in[0..l]\setminus {b}\}$ on the local Pareto front is bounded by
        \[
            \sum_{i=1}^{l-b}\frac{e\mu n}{(1-p_c)i}
            +
            \sum_{i=1}^{b}\frac{e\mu n}{(1-p_c)i}
            \le
            \frac{2e\mu n}{1-p_c}\sum_{i=1}^{l}\frac{1}{i}
            =
            O\left(\frac{\mu n}{1-p_c}\log l\right).
        \]

        It remains to fill the population with local Pareto-optimal solutions. Let $q\ge l+1$ denote the current number of local Pareto-optimal solutions in the population. If $q<\mu$, then at least one non-local solution remains in the population. Since the local Pareto front is fully covered, every such non-local solution is dominated by a local Pareto-optimal solution with the same suffix value $\left|\bmx^{(l)}\right|_1$ (i.e., the number of 1-bits in the last $l$ bits). Selecting one of the $q$ local Pareto-optimal solutions, not applying crossover, and flipping no bit creates an additional local Pareto-optimal solution. The probability of this event is at least 
        \[
            \frac{q}{\mu}(1-p_c)
            \left(1-\frac1n\right)^n
            \ge
            \frac{(1-p_c)q}{4\mu}.
        \]
        The environmental selection then removes a dominated non-local solution, increasing $q$ by one. Thus, the additional expected running time is
        \[
            \sum_{q=l+1}^{\mu-1}
            \frac{4\mu}{(1-p_c)q}
            =
            O\!\left(
                \frac{\mu}{1-p_c}
                \log\frac{\mu}{l+1}
            \right).
        \]
        Under the standard assumption $\mu\le2^n$, this term is absorbed by the final bound. If a global Pareto-optimal solution is found during this phase, the remaining part of the phase can be skipped.

        Next, we analyze \textbf{Phase~3}. At the beginning of this phase, the population $P$ satisfies
        $
            P\subseteq S^{\mathrm{loc}}
        $and 
        $
            \bm f(P)=F^{\mathrm{loc}}.
        $
        Consider two local Pareto-optimal solutions $\bmx$ and $\bmy$ corresponding to different objective vectors, and let
        \[
            j=\frac{1}{2}H(\bmx^{(N)},\bmy^{(N)}).
        \]
        Since both solutions contain exactly $k$ 0-bits in the first $N$ positions, they have exactly $k-j$ common 0-bits and $N-k-j$ common 1-bits. If $j<k$, the algorithm can select $\bmy$, not apply crossover, and flip one common 0-bit to 1 and one common 1-bit to 0. The resulting offspring remains local Pareto optimal and has the same objective vector as $\bmy$, while its Hamming distance from $\bmx$ in the first $N$ positions increases by two.
        
        By successively performing the above objective-preserving two-bit mutation, the Hamming distance between the first $N$ bits of the two solutions can be increased from $2j$ to $2k$. Since each solution has exactly $k$ 0-bits in these positions, their sets of 0-bit positions are then disjoint. Uniform crossover between these two solutions can therefore select the 1-bit at all their $2k$ different positions and produce an offspring whose first $N$ bits are all 1, which is a global Pareto-optimal solution. By Lemma~\ref{lem:successful_sequence}, the probability that the algorithm completes the required $k-j$ mutation steps followed by the crossover step is at least
        \[
            \frac{p_c}{e\mu^2 4^k}
            \prod_{r=j}^{k-1}
            \frac{(1-p_c)(k-r)(N-k-r)}{3e\mu n^2}.
        \]
        The most conservative case is $j=0$, for which Lemma~\ref{lem:successful_sequence} gives the lower bound
        \[
        \Omega\left(
            \frac{p_c\sqrt{k}}{\mu^{k+2}}
            \left(
                \frac{(1-p_c)kN}{C n^2}
            \right)^k
        \right)
        \]
        for some constant $C>0$. 

        We now explain how this probability yields an expected running time. A trial starts with any two local Pareto-optimal solutions corresponding to different objective vectors. It is successful if the algorithm consecutively performs all required objective-preserving mutations and then the crossover step described above. Otherwise, the trial ends when the first required event fails. Thus, each trial lasts at most $k+1$ iterations.

        If a trial fails without producing a global Pareto-optimal solution, another trial can be started from the current population. Indeed, every solution outside $S^{\mathrm{loc}}\cup S^*$ is dominated by a represented local Pareto-optimal solution with the same number of suffix 1-bits and is therefore removed. If a local Pareto-optimal offspring is accepted, the population still consists only of local Pareto-optimal solutions. Moreover, as shown in Phase~2, all objective vectors in $F^{\mathrm{loc}}$ remain represented before a global Pareto-optimal solution is found. Hence, after every unsuccessful trial, the population still satisfies
        $
            P\subseteq S^{\mathrm{loc}}
            \text{and}
            \bm f(P)=F^{\mathrm{loc}},
        $
        so the same argument can be restarted with a new pair of local Pareto-optimal solutions.

        For every trial, conditional on the complete search history before it starts, the success probability is at least $q$. This holds because a trial starting with prefix Hamming distance $2j$ requires no more successful mutation steps than the conservative case $j=0$. Therefore, the expected number of trials until success is at most $1/q$, even though the trials are not necessarily independent. Since each trial contains at most $k+1$ iterations, the expected running time of the crossover-based path is
        \[
        \begin{aligned}
            O\!\left(\frac{k+1}{q}\right)
            &=
            O\!\left(
                \frac{\mu^{k+2}\sqrt{k}}{p_c}
                \left(
                    \frac{C n^2}{(1-p_c)kN}
                \right)^k
            \right)
            =
            O\!\left(
                \frac{\mu^2\sqrt{k}}{p_c}
                \left(
                    \frac{C\mu n^2}{(1-p_c)kN}
                \right)^k
            \right).
        \end{aligned}
        \]
        
        Alternatively, a global Pareto-optimal solution can be generated directly by mutation. More precisely, the algorithm selects a local Pareto-optimal solution, does not apply crossover, flips its $k$ 0-bits in the first $N$ positions, and keeps the remaining $N-k$ bits in these positions unchanged (it is not necessary to consider the last $l$ bits). The probability of this event is at least
        \[
            \frac{1}{\mu}\cdot(1-p_c)\cdot
            \frac{1}{n^k}
            \left(1-\frac{1}{n}\right)^{N-k}
            =
            \Omega\left(
            \frac{1-p_c}{\mu n^k}
            \right).
        \]
        Therefore, the expected running time of this mutation-only path is
        $
            O(
            \frac{\mu n^k}{1-p_c}
            ).
        $
        Combining the crossover-based and mutation-only paths, the expected running time of Phase~3 is bounded by
        \[
            O\left(
            \min\left\{
                \frac{\mu n^k}{1-p_c},
                \;
                \frac{\mu^2\sqrt{k}}{p_c}
                    \left(
                    \frac{C\mu n^2}{(1-p_c)kN}
                    \right)^k
                \right\}
            \right).
        \]

        Finally, we consider the last phase, i.e., \textbf{Phase~4}. Suppose that the first global Pareto-optimal solution found has $b$ 1-bits in its last $l$ positions. By Lemma~2, every global Pareto-front objective vector, once found, is preserved. As in Phase~2, selecting a global Pareto-optimal solution, not applying crossover, flipping one bit in the last $l$ positions, and keeping all other bits unchanged moves to a neighboring objective vector on the global Pareto front. Applying the same fitness-level argument gives an expected running time of
        $
            O\left(\frac{\mu n}{1-p_c}\log l\right)
        $
        for covering all objective vectors in $F^*$.
        
        Combining this bound with the bounds for the other phases gives
        \[
        \begin{aligned}
            O\Bigg(
            &\frac{\mu n}{1-p_c}
            \left(
                \log\frac{N}{k}+2\log l
            \right)
            +
            \min\left\{
                \frac{\mu n^k}{1-p_c},
                \frac{\mu^2\sqrt{k}}{p_c}
                \left(
                    \frac{C\mu n^2}
                    {(1-p_c)kN}
                \right)^k
            \right\}
            \Bigg).
        \end{aligned}
        \]
        Since
        $
            \log\frac{N}{k}+2\log l
            =
            \log\frac{l^2N}{k}
        $
        and $N=n-l$, the final result is
        \[
            O\!\left(
                \frac{\mu n}{1-p_c}
                \log\frac{l^2(n-l)}{k}
                +
                \min\left\{
                    \frac{\mu n^k}{1-p_c},
                    \frac{\mu^2\sqrt{k}}{p_c}
                    \left(
                        \frac{C\mu n^2}
                        {(1-p_c)k(n-l)}
                    \right)^k
                \right\}
            \right),
        \]
        which proves Theorem~\ref{thm:sms-crossover}.
    \end{proof}

\subsection{SMS-EMOA with Total Hamming Distance Maximization}

    In this subsection, we provide the detailed proof of Theorem~\ref{thm:sms-thd}. Following the order in the main text, Lemma~\ref{lem:thd-pair} analyzes the expected running time required in Phase~3 to obtain two complementary local Pareto-optimal solutions, and Lemma~\ref{lem:complementary-crossover} bounds the one-step success probability required in Phase~4 to generate a global Pareto-optimal solution. Lemma~\ref{lem:DP-expression} characterizes the total Hamming distance of a population, while Lemma~\ref{lem:beneficial-mutation-progress} quantifies the progress achieved by beneficial mutations. We first prove Lemmas~\ref{lem:DP-expression} and \ref{lem:beneficial-mutation-progress}, which are used in the proof of Lemma~\ref{lem:thd-pair}, and then prove Lemma~\ref{lem:complementary-crossover} and Theorem~\ref{thm:sms-thd}.


    \begin{proof} [\textbf{Proof of Lemma~\ref{lem:DP-expression}}]
        We let $D(P)$ denote the total Hamming distance of population $P$. Consider a bit position $i\in[1..n]$. By definition, $m_i$ individuals in $P$ have a 0-bit at position $i$, while the remaining $\mu-m_i$ individuals have a 1-bit. Hence, this position contributes 
        $
            2m_i(\mu-m_i)
        $
        to the total Hamming distance, where the factor 2 accounts for the two possible orders of each pair. Summing over all bit positions gives
        \[
            D(P)
            =
            \sum_{\substack{\bmx,\bmy\in P\\\bmx\ne\bmy}}
            H(\bmx,\bmy)
            =
            \sum_{i=1}^{n}2m_i(\mu-m_i)
            =
            2\mu M-2\sum_{i=1}^{n}m_i^2,
        \]
        where $M=\sum_{i=1}^{n}m_i$ denotes the total number of 0-bits in the population, which is fixed.
        Since $2\mu M$ is fixed, maximizing $D(P)$ is equivalent to
        minimizing
        $
            \sum_{i=1}^{n}m_i^2.
        $
    \end{proof}

    \begin{proof}[\textbf{Proof of Lemma~\ref{lem:beneficial-mutation-progress}}]
        Let $D^{(N)}(P)$ be the total prefix Hamming distance, i.e., 
        $
        D^{(N)}(P)=\sum_{\bmx,\bmy\in P:\bmx\ne\bmy}
        H(\bmx^{(N)},\bmy^{(N)}),
        $
       where $H(\bmx^{(N)},\bmy^{(N)})=2\bigl(k-|I_0(\bmx)\cap I_0(\bmy)|\bigr)$ and $I_0(\bmx)=\{i\in[1..N]\mid x_i=0\}$.
        Let a pair $(i,j)$ (Definition~\ref{def:balance-mutation}) belongs to $\mathcal{B}(\bmy)$ and let $\bmy'$ be obtained from $\bmy$ by flipping only $y_i=0$ to 1 and $y_j=1$ to 0. Since $i,j\in[1..N]$, this mutation preserves the number of 0-bits in the first $N$ positions and leaves the last $l$ bits unchanged. Thus, we have
        \[
            \bmy'\in S^{\mathrm{loc}}
            \qquad\text{and}\qquad
            \bm f(\bmy')=\bm f(\bmy).
        \]
        Let
        $
            P'=(P\setminus\{\bmy\})\cup\{\bmy'\}.
        $
        Replacing $\bmy$ by $\bmy'$ decreases $m_i$ by one, increases $m_j$ by one, and leaves all other $m_h$ unchanged. Applying Lemma~\ref{lem:DP-expression} to the first $N$ positions gives
        \[
            \begin{aligned}
                &D^{(N)}(P')-D^{(N)}(P)\\
                &=
                2(m_i-1)(\mu-m_i+1)
                +2(m_j+1)(\mu-m_j-1)
                -2m_i(\mu-m_i)
                -2m_j(\mu-m_j)\\
                &=
                4(m_i-m_j-1) \ge 4,
            \end{aligned}
        \]
        where the last inequality follows from $m_i\ge m_j+2$ for every $(i,j)\in\mathcal{B}(\bmy)$, as given in Definition~\ref{def:balance-mutation}.

        We next derive lower bounds on the number of beneficial flip pairs and on their aggregate contribution to the increase in $D^{(N)}(P)$. Consider all triples $(\bmy,i,j)$ such that $\bmy\in P$, $i,j\in[1..N]$, $y_i=0$, and $y_j=1$. Each triple represents a possible two-bit mutation that changes $y_i$ from 0 to 1 and $y_j$ from 1 to 0, thereby moving one 0-bit occurrence from position $i$ to position $j$. As shown above, if the resulting offspring replaces $\bmy$, the change in the total prefix Hamming distance is
        $
            4(m_i-m_j-1).
        $
        Thus, the value $m_i-m_j-1$ is one quarter of the signed change associated with this mutation. It is positive exactly when $m_i\ge m_j+2$, i.e., when $(i,j)$ is a beneficial flip pair, and is non-positive otherwise. To measure the aggregate signed contribution of all possible two-bit mutations, we define
        \[
            A(P)
            =
            \sum_{\bmy\in P}
            \sum_{\substack{i\in[1..N]\\y_i=0}}
            \sum_{\substack{j\in[1..N]\\y_j=1}}
            (m_i-m_j-1).
        \]
        We calculate $A(P)$ by considering the three terms $m_i$, $-m_j$, and $-1$ separately. First, fix a position $i\in[1..N]$. There are exactly $m_i$ individuals $\bmy\in P$ satisfying $y_i=0$. For each such individual, there are exactly $N-k$ positions $j$ satisfying $y_j=1$, since every individual in $S^{\mathrm{loc}}$ has exactly $N-k$ prefix 1-bits. Each of these triples contributes $m_i$ through the first term. Hence, the total contribution of all $m_i$ terms is
        \[
            \sum_{\bmy\in P}
            \sum_{\substack{i\in[1..N]\\y_i=0}}
            \sum_{\substack{j\in[1..N]\\y_j=1}}
            m_i
            =
            (N-k)\sum_{i=1}^{N}m_i^2.
        \]
        Second, fix a position $j\in[1..N]$. Exactly $\mu-m_j$ individuals satisfy $y_j=1$. Each such individual has exactly $k$ prefix positions $i$ satisfying $y_i=0$, and each corresponding triple contributes $m_j$ through the second term. Therefore, the total contribution of all $m_j$ terms is
        \[
            \sum_{\bmy\in P}
            \sum_{\substack{i\in[1..N]\\y_i=0}}
            \sum_{\substack{j\in[1..N]\\y_j=1}}
            m_j
            =
            k\sum_{j=1}^{N}m_j(\mu-m_j).
        \]
        Finally, every individual has exactly $k(N-k)$ ordered pairs $(i,j)$ satisfying $y_i=0$ and $y_j=1$. Since the population contains $\mu$ individuals, the number of triples is $\mu k(N-k)$, and hence the total contribution of the constant term $-1$ is $-\mu k(N-k)$. Combining the three contributions gives
        \[
        \begin{aligned}
            A(P)
            &=
            (N-k)\sum_{i=1}^{N}m_i^2
            -
            k\sum_{j=1}^{N}m_j(\mu-m_j)
            -
            \mu k(N-k).
        \end{aligned}
        \]
        Since every individual has exactly $k$ prefix 0-bits, we have
        $
        \sum_{i=1}^{N}m_i=k\mu.
        $
        Using this equality, we obtain
        \[
        \begin{aligned}
            A(P)
            &=
            (N-k)\sum_{i=1}^{N}m_i^2
            -
            k\left(
                \mu\sum_{j=1}^{N}m_j
                -
                \sum_{j=1}^{N}m_j^2
            \right)
            -
            \mu k(N-k) \\
            &=
            N\sum_{i=1}^{N}m_i^2
            -
            k^2\mu^2
            -
            \mu k(N-k).
        \end{aligned}
        \]
        Let
        $
            R(P)
            =
            \sum_{i=1}^{N}m_i(m_i-1)
            =
            \sum_{i=1}^{N}m_i^2-k\mu.
        $
        The quantity $R(P)$ counts, over all ordered pairs of distinct individuals, the number of prefix positions at which both individuals have a 0-bit. Substituting $\sum_{i=1}^{N}m_i^2=R(P)+k\mu$ into the expression for $A(P)$ yields
        \[
        \begin{aligned}
            A(P)
            &=
            N\bigl(R(P)+k\mu\bigr)
            -
            k^2\mu^2
            -
            \mu k(N-k) \\
            &=
            NR(P)-k^2\mu(\mu-1).
        \end{aligned}
        \]
        We next relate $R(P)$ to the potential $V(P)$. For an ordered pair of distinct individuals, each individual has $k$ prefix 0-bits, and every common 0-bit reduces their Hamming distance by 2. Summing over all ordered pairs gives
        \[
            D^{(N)}(P)
            =
            2k\mu(\mu-1)-2R(P).
        \]
        As long as $D^{(N)}(P)<S=2(k-1)\mu(\mu-1)+2$, we have $V(P)=S-D^{(N)}(P)$. Thus,
        we obtain
        \[
        \begin{aligned}
            V(P)
            &=
            2(k-1)\mu(\mu-1)+2
            -
            2k\mu(\mu-1)
            +
            2R(P) \\
            &=
            2R(P)-2\mu(\mu-1)+2.
        \end{aligned}
        \]
        Therefore,
        $
            R(P)
            =
            \frac{V(P)}{2}
            +
            \mu(\mu-1)-1.
        $
        Substituting this equality into $A(P)=NR(P)-k^2\mu(\mu-1)$ gives
        \[
        \begin{aligned}
            A(P)
            &=
            \frac{N}{2}V(P)
            +
            \mu(\mu-1)(N-k^2)
            -
            N.
        \end{aligned}
        \]
        Under the condition $N\ge2k^2$, we have $N-k^2\ge N/2$. Moreover, $\mu\ge l+1\ge2$ implies $\mu(\mu-1)\ge2$. Consequently,
        \[
            \mu(\mu-1)(N-k^2)-N
            \ge
            2\cdot\frac{N}{2}-N
            =
            0,
        \]
        and hence
        $
            A(P)\ge\frac{N}{2}V(P).
        $
        
        It remains to extract the contribution of the beneficial flip pairs from $A(P)$. If $(i,j)\notin\mathcal{B}(\bmy)$, then $m_i<m_j+2$ and therefore $m_i-m_j-1\le0$. Thus, all terms associated with non-beneficial pairs are non-positive. Removing these terms can only increase the sum, which gives
        \[
            \sum_{\bmy\in P}
            \sum_{(i,j)\in\mathcal{B}(\bmy)}
            (m_i-m_j-1)
            \ge
            A(P)
            \ge
            \frac{N}{2}V(P).
        \]
        Since every beneficial pair satisfies $m_i-m_j-1\le\mu$, we further have
        \[
            \mu
            \sum_{\bmy\in P}
            |\mathcal{B}(\bmy)|
            \ge
            \sum_{\bmy\in P}
            \sum_{(i,j)\in\mathcal{B}(\bmy)}
            (m_i-m_j-1)
            \ge
            \frac{N}{2}V(P).
        \]
        Dividing by $\mu^2$ yields
        \[
            \mathbb{E}_{\bmy\sim P}
            \bigl[|\mathcal{B}(\bmy)|\bigr]
            =
            \frac{1}{\mu}
            \sum_{\bmy\in P}
            |\mathcal{B}(\bmy)|
            \ge
            \frac{N}{2\mu^2}V(P).
        \]
        Moreover, since a beneficial pair $(i,j)$ increases $D^{(N)}(P)$ by $4(m_i-m_j-1)$, its aggregate expected contribution satisfies
        \[
        \begin{aligned}
            \mathbb{E}_{\bmy\sim P}
            \left[
                \sum_{(i,j)\in\mathcal{B}(\bmy)}
                4(m_i-m_j-1)
            \right]
            &=
            \frac{4}{\mu}
            \sum_{\bmy\in P}
            \sum_{(i,j)\in\mathcal{B}(\bmy)}
            (m_i-m_j-1) 
            \ge
            \frac{2N}{\mu}V(P).
        \end{aligned}
        \]
        This proves both statements.
    \end{proof}

    \begin{proof}[\textbf{Proof of Lemma~\ref{lem:thd-pair}}]
        Let
        \[
            D^{(N)}(P)
            =
            \sum_{\substack{\bmx,\bmy\in P\\\bmx\ne\bmy}}
            H(\bmx^{(N)},\bmy^{(N)})
        \]
        denote the total Hamming distance restricted to the first $N$ positions. For each $\bmx\in P$, let $I_0(\bmx)=\{i\in[1..N]\mid x_i=0\}$ be the set of 0-bit positions in $\bmx^{(N)}$. Since every solution in $S^{\mathrm{loc}}$ contains exactly $k$ prefix 0-bits, we have $H(\bmx^{(N)},\bmy^{(N)})=2\bigl(k-|I_0(\bmx)\cap I_0(\bmy)|\bigr)$.
        Hence, if no pair of solutions has prefix Hamming distance $2k$, then every ordered pair has distance at most $2(k-1)$, implying
        $
            D^{(N)}(P)
            \le
            2(k-1)\mu(\mu-1).
        $
    
        We define the potential
        \[
            V(P)
            =
            \max\left\{
                2(k-1)\mu(\mu-1)+2-D^{(N)}(P),
                0
            \right\}.
        \]
        Since every prefix Hamming distance is even,
        $D^{(N)}(P)$ is also even. Therefore, $V(P)=0$ implies
        $
            D^{(N)}(P)
            \ge
            2(k-1)\mu(\mu-1)+2,
        $
        which guarantees the existence of two solutions
        $\bmx,\bmy\in P$ satisfying
        $
            H(\bmx^{(N)},\bmy^{(N)})=2k.
        $

        We next analyze the progress produced by beneficial mutations under the THDM environmental selection. Let $\bmy\in P$ be the selected parent, let $(i,j)\in\mathcal{B}(\bmy)$, and let $\bmy'$ be obtained by flipping only $y_i=0$ and $y_j=1$. This mutation preserves both the objective vector and the suffix:
        $
            \bm f(\bmy')=\bm f(\bmy)
            \text{and}
            \bmy'^{(l)}=\bmy^{(l)}.
        $
        Since $\bm f(P)=F^{\mathrm{loc}}$, the objective vector of $\bmy'$ is already represented in $P$. Consequently, both $\bmy$ and $\bmy'$ have zero hypervolume contribution in
        $
            Q=P\cup\{\bmy'\},
        $
        and hence
        $
            \{\bmy,\bmy'\}\subseteq Z_{\min}.
        $
        
        Let
        $
            P'=(P\setminus\{\bmy\})\cup\{\bmy'\}.
        $
        Deleting $\bmy'$ restores the original population $P$, whereas deleting $\bmy$ gives $P'$. Since $\bmy$ and $\bmy'$ have identical suffixes, Lemma~\ref{lem:beneficial-mutation-progress} gives
        \[
        \begin{aligned}
            D(P')-D(P)
            &=
            D^{(N)}(P')-D^{(N)}(P)\\
            &=
            4(m_i-m_j-1)
            \ge4.
        \end{aligned}
        \]
        Let $P^+$ denote the population obtained after environmental selection.
        Since deleting $\bmy$ is a feasible choice and the THDM rule selects a deletion that maximizes the total Hamming distance of the remaining population, we have
        \[
            D(P^+)
            \ge
            D(P')
            \ge
            D(P)+4(m_i-m_j-1).
        \]
        Thus, every beneficial mutation guarantees an increase of at least $4(m_i-m_j-1)$ in the full total Hamming distance after environmental selection. This increase need not occur entirely in the first $N$ positions if another individual in $Z_{\min}$ is deleted.
        
        We therefore define a potential based on the full total Hamming distance. Let
        \[
            D(P)=D^{(N)}(P)+D^{(l)}(P),
        \]
        where $D^{(l)}(P)$ denotes the contribution of the last $l$ positions.
        If no pair has prefix Hamming distance $2k$, then
        $
            D^{(N)}(P)
            \le
            2(k-1)\mu(\mu-1).
        $
        For each suffix position, its contribution to the ordered total Hamming distance is at most
        $
            \left\lfloor\frac{\mu^2}{2}\right\rfloor.
        $
        Consequently, in the absence of a complementary pair,
        \[
            D(P)
            \le
            B
            :=
            2(k-1)\mu(\mu-1)
            +
            l\left\lfloor\frac{\mu^2}{2}\right\rfloor.
        \]
        We define
        $
            \widehat V(P)
            =
            \max\{B+2-D(P),0\}.
        $
        Since $D(P)$ is even, $\widehat V(P)=0$ guarantees the existence of two solutions whose first $N$ bits have Hamming distance $2k$.
        
        Conditional on selecting $\bmy$, a prescribed beneficial mutation $(i,j)\in\mathcal{B}(\bmy)$ is generated if crossover is not applied, exactly bits $i$ and $j$ are flipped, and all remaining bits are unchanged. This event occurs with probability at least
        $
            (1-p_c)\frac{1}{n^2}
            \left(1-\frac{1}{n}\right)^{n-2}
            \ge
            \frac{1-p_c}{en^2}.
        $
        The uniform selection of the parent is included in the expectation over
        $\bmy\sim P$.
        
        We divide the drift analysis into two cases. First, suppose that
        $\widehat V(P)\ge4\mu$. Since
        $
            4(m_i-m_j-1)\le4(\mu-1)<4\mu,
        $
        the improvement produced by any beneficial mutation is not truncated by the definition of $\widehat V(P)$. Therefore, using Lemma~\ref{lem:beneficial-mutation-progress}, we obtain
        \[
        \begin{aligned}
            &\mathbb{E}\!\left[
                \widehat V(P_t)-\widehat V(P_{t+1})
                \mid P_t=P
            \right]
            \ge
            \frac{1-p_c}{en^2}
            \mathbb{E}_{\bmy\sim P}
            \left[
                \sum_{(i,j)\in\mathcal{B}(\bmy)}
                4(m_i-m_j-1)
            \right]
            \ge
            \frac{2(1-p_c)N}{e\mu n^2}V(P).
        \end{aligned}
        \]
        As long as no complementary pair exists, $V(P)$ is a positive even integer and hence $V(P)\ge2$. Thus,
        \[
            \mathbb{E}\!\left[
                \widehat V(P_t)-\widehat V(P_{t+1})
                \mid P_t=P
            \right]
            \ge
            \frac{4(1-p_c)N}{e\mu n^2}.
        \]
        Since
        $
            \widehat V(P)
            \le
            B+2
            =
            O\bigl((k+l)\mu^2\bigr),
        $
        the additive drift theorem gives
        $
            O\!\left(
                \frac{(k+l)\mu^3n^2}
                {(1-p_c)N}
            \right)
        $
        expected iterations until either a complementary pair is found or
        $\widehat V(P)<4\mu$.
        
        It remains to consider the case
        $
        0<\widehat V(P)<4\mu.
        $
        By Lemma~\ref{lem:beneficial-mutation-progress},
        \[
            \mathbb{E}_{\bmy\sim P}
            \bigl[|\mathcal{B}(\bmy)|\bigr]
            \ge
            \frac{N}{2\mu^2}V(P)
            \ge
            \frac{N}{\mu^2}.
        \]
        Hence, a beneficial mutation occurs with probability at least
        $
            \frac{(1-p_c)N}{e\mu^2n^2}.
        $
        Every such mutation increases the full total Hamming distance by at least $4$ and therefore decreases the positive potential $\widehat V(P)$ by at least $2$. The additive drift theorem consequently gives an additional expected time of
        $
            O\!\left(
                \frac{\mu^3n^2}
                {(1-p_c)N}
            \right).
        $
        Combining the two cases, the expected running time until the population contains two solutions whose first $N$ bits have Hamming distance $2k$ is
        $
            O\!\left(
                \frac{(k+l)\mu^3n^2}
                {(1-p_c)N}
            \right).
        $
    \end{proof}

    \begin{proof}[\textbf{Proof of Lemma~\ref{lem:complementary-crossover}}]
        Let $\bmx,\bmy\in S^{\mathrm{loc}}$ satisfy
        $
            H(\bmx^{(N)},\bmy^{(N)})=2k.
        $
        Since each of them contains exactly $k$ 0-bits in the first $N$ positions, their sets of prefix 0-bit positions are disjoint. Therefore, at each of the $2k$ positions at which the two parents differ, exactly one parent has a 1-bit.
    
        The algorithm selects $\bmx$ and $\bmy$ as the two parents with probability at least ${1}/{\mu^2}$ and applies crossover with probability $p_c$. Uniform crossover selects the 1-bit at each of the $2k$ differing positions with probability $1/2$. Hence, it generates an offspring whose first $N$ bits are all 1 with probability
        $
            2^{-2k}=4^{-k}.
        $
        The subsequent bit-wise mutation leaves all first $N$ bits unchanged with probability at least
        $
            \left(1-\frac{1}{n}\right)^N
            \ge
            \left(1-\frac{1}{n}\right)^{n-1}
            \ge
            \frac{1}{e}.
        $
        No restriction is needed on the mutation of the last $l$ bits, since every solution whose first $N$ bits are all 1 belongs to $S^*$.
    
        Consequently, the probability of generating a solution in $S^*$ in one iteration is at least
        $
            \frac{p_c}{e\mu^2 4^k}.
        $
    \end{proof}

    \begin{proof}   [\textbf{Proof of Theorem~\ref{thm:sms-thd}}]
         We use the five optimization phases given in Definition~\ref{def:thd-phase-decomposition}, which differ from the phase decomposition for SMS-EMOA without the diversity mechanism mainly in the third phase: replaces the random deletion among individuals with the same minimum hypervolume contribution, especially those sharing the same objective vector, by a deletion that maximizes the total Hamming distance of the remaining population, thereby creating two local-front solutions whose first $N$ bits have Hamming distance $2k$ and can then be used in Phase~4 to cross the gap by crossover.
        \begin{enumerate} [label=\textbf{Phase \arabic*:}, leftmargin=*]
            \item Find the first local Pareto-optimal solution.
            \item Discover all objective vectors on the local front and fill the population with local Pareto-optimal solutions.
            \item Create two local-front solutions whose first $N$ bits have Hamming distance $2k$ by using the total Hamming distance maximization tie-breaking rule.
            \item Find the first objective vector on the Pareto front.
            \item Find the remaining objective vectors on the Pareto front.
        \end{enumerate}

       The first phase, the second phase, and the last phase are identical to the corresponding phases in the proof for SMS-EMOA with crossover but without the diversity mechanism (Theorem~\ref{thm:sms-crossover}). More precisely, the expected running time to find the first local Pareto-optimal solution is $O\left(\frac{\mu n}{1-p_c}\log\frac{N}{k}\right)$, and the expected running time to discover all objective vectors on the (local) Pareto front is $O\left(\frac{\mu n}{1-p_c}\log l\right)$.

        \medskip
        \noindent\textbf{Phase 3: Creating a pair of local-front solutions with prefix Hamming distance $2k$.}

        At the beginning of Phase~3, the population $P$ satisfies
        $
        P\subseteq S^{\mathrm{loc}}
        \text{and}
        \bm f(P)=F^{\mathrm{loc}}.
        $
        Thus, every individual contains exactly $k$ 0-bits in its first $N$ positions. For $\bmx\in P$, let $I_0(\bmx)$ denote the set of these 0-bit positions. For any $\bmx,\bmy\in P$, we have
        $
        H(\bmx^{(N)},\bmy^{(N)})=2\bigl(k-|I_0(\bmx)\cap I_0(\bmy)|\bigr).
        $
        Hence, the desired distance $2k$ is attained exactly when the two solutions have disjoint sets of prefix 0-bits, in which case they form the complementary parent pair required by crossover. To measure the progress towards such a pair, we consider the total prefix Hamming distance
        \[
            D^{(N)}(P)
            =
            \sum_{\substack{\bmx,\bmy\in P\\\bmx\ne\bmy}}
            H(\bmx^{(N)},\bmy^{(N)}).
        \]
        If no complementary pair exists, then every pair of distinct individuals shares at least one prefix 0-bit position and consequently has prefix Hamming distance at most $2(k-1)$. Since the sum defining $D^{(N)}(P)$ is taken over all $\mu(\mu-1)$ ordered pairs of distinct individuals, we have
        $
        D^{(N)}(P)
        \le
        2(k-1)\mu(\mu-1).
        $
        This motivates the potential
        \[
            V(P)
            =
            \max\left\{
                2(k-1)\mu(\mu-1)+2-D^{(N)}(P),
                0
            \right\}.
        \]
        Since every Hamming distance between two binary strings containing the same number of 0-bits is even, $D^{(N)}(P)$ is also even. Therefore, $V(P)=0$ implies that $D^{(N)}(P)$ exceeds the largest possible value in the absence of a complementary pair, which guarantees that the population contains two solutions whose first $N$ bits have Hamming distance $2k$.
        
        We next explain how the THDM rule drives the potential towards zero. For each prefix position $i\in[1..N]$, let $m_i$ denote the number of individuals in $P$ having a 0-bit at position $i$. By Lemma~\ref{lem:DP-expression}, the prefix diversity can be expressed in terms of these values as
        $
        D^{(N)}(P)=\sum_{i=1}^{N}2m_i(\mu-m_i).
        $
        Moreover, since every individual contains exactly $k$ prefix 0-bits, the total number of prefix 0-bit occurrences satisfies
        $
        \sum_{i=1}^{N}m_i=k\mu
        $
        and remains fixed throughout Phase~3. Consequently, increasing $D^{(N)}(P)$ is equivalent to distributing the prefix 0-bit occurrences more evenly across the first $N$ positions.

        Such a more balanced distribution can be achieved by a beneficial mutation that moves one 0-bit occurrence from an overrepresented position to an underrepresented position. More precisely, suppose that two positions $i,j\in[1..N]$ satisfy $m_i\ge m_j+2$. We call $i$ a \emph{bad position} and $j$ a \emph{good position}, since relatively many individuals have a 0-bit at position $i$, whereas relatively few have a 0-bit at position $j$. Since $m_i>m_j$, there must exist an individual $\bmy\in P$ satisfying $y_i=0$ and $y_j=1$. To see this, let $A_i=\{\bmy\in P\mid y_i=0\}$ and $A_j=\{\bmy\in P\mid y_j=0\}$. Then $|A_i|=m_i$ and $|A_j|=m_j$. If no such individual existed, every individual with $y_i=0$ would also satisfy $y_j=0$, implying $A_i\subseteq A_j$ and hence $m_i\le m_j$, a contradiction. Therefore, we call $(i,j)$ as a beneficial flip pair (Definition~\ref{def:balance-mutation}) for $\bmy$, i.e., $(i,j)\in\mathcal{B}(\bmy)$, where $\mathcal{B}(\bmy)$ denotes the set of beneficial flip pairs of $\bmy$. Flipping $y_i$ from 0 to 1 and $y_j$ from 1 to 0 moves one 0-bit occurrence from the bad position $i$ to the good position $j$. The resulting offspring $\bmy'$ contains the same number of prefix 0-bits as $\bmy$ and has the same last $l$ bits. Hence, $\bmy'\in S^{\mathrm{loc}}$, $\bm f(\bmy')=\bm f(\bmy)$, and $\bmy'^{(l)}=\bmy^{(l)}$. By Lemma~\ref{lem:beneficial-mutation-progress} and $m_i\ge m_j +2$, we can derive that replacing $\bmy$ by $\bmy'$ increases the prefix diversity by
        \[
            D^{(N)}(P')
            -
            D^{(N)}(P)
            =
            4(m_i-m_j-1)\ge4.
        \]

        Such progress is preserved by the THDM environmental selection in terms of the full total Hamming distance. Let
        $
        Q=P\cup\{\bmy'\}
        $
        and
        $
        P'=(P\setminus\{\bmy\})\cup\{\bmy'\}.
        $
        Since $\bmy$ and $\bmy'$ have the same objective vector, both belong to the tie set $Z_{\min}$. Deleting $\bmy'$ restores the original population $P$, whereas deleting $\bmy$ gives $P'$. Moreover, since $\bmy$ and $\bmy'$ have identical last $l$ bits, Lemma~\ref{lem:beneficial-mutation-progress} yields
        \[
        \begin{aligned}
            D(P')-D(P)
            &=
            D^{(N)}(P')-D^{(N)}(P)\\
            &=
            4(m_i-m_j-1)
            \ge4.
        \end{aligned}
        \]
        Therefore, deleting $\bmy'$ cannot be selected by the THDM rule, because deleting $\bmy$ produces a population with a strictly larger total Hamming distance. If another individual in $Z_{\min}$ is deleted, the total Hamming distance of the resulting population is at least $D(P')$, since THDM maximizes this quantity. Hence, the beneficial offspring is retained and the full total Hamming distance increases by at least
        $
        4(m_i-m_j-1).
        $
        
        When another tied individual is deleted, part of this increase may be contributed by the last $l$ positions, so the same increase is not necessarily preserved in $D^{(N)}(P)$. Lemma~\ref{lem:thd-pair} accounts for this suffix contribution by analyzing the full total Hamming distance. Together with Lemma~\ref{lem:beneficial-mutation-progress}, which bounds the number and aggregate contribution of beneficial flip pairs, it shows that the expected number of fitness evaluations until the population contains two local Pareto-optimal solutions $\bmx,\bmy$ satisfying
        $
            H(\bmx^{(N)},\bmy^{(N)})=2k
        $
        is
        \[
            O\!\left(
                \frac{(k+l)\mu^3n^2}
                {(1-p_c)N}
            \right)
            =
            O\!\left(
                \frac{(k+l)\mu^3n^2}
                {(1-p_c)(n-l)}
            \right),
        \]
        where $N=n-l$. If a global Pareto-optimal solution is generated before such a pair is obtained, the remaining part of this phase can be skipped.
    
        \medskip
        \noindent\textbf{Phase 4: Finding the first global Pareto-optimal solution.}

        After Phase 3, the population contains two local solutions $\bmx$ and $\bmy$ whose first $N$ bits have Hamming distance $2k$.
        This complementary pair may be lost during environmental selection. For example, let $k=3$ and $l=2$, with $\mid$ separating the prefix and suffix. Replacing $000111\mid01$ with $100101\mid01$ changes its prefix distances to $111000\mid00$ and $001011\mid11$ from $(6,2)$ to $(4,4)$. The total Hamming distance stays the same, so THDM may accept the offspring even though the only complementary pair is lost. We therefore count fitness evaluations according to whether the current population contains a complementary pair.

        Whenever a complementary pair is present, Lemma~\ref{lem:complementary-crossover} gives a probability of at least $p_c/(e\mu^2 4^k)$ that the next offspring is globally Pareto optimal. Thus, the expected number of fitness evaluations performed while a complementary pair is present is at most $e\mu^2 4^k/p_c$.

        Whenever no complementary pair is present, $V(P)\ge 2$. By the proof of Lemma~\ref{lem:thd-pair}, beneficial mutations then contribute an expected increase in $D(P)$ of at least
        \[
        \frac{2(1-p_c)N}{e\mu n^2}V(P)
        \ge \frac{4(1-p_c)N}{e\mu n^2}
        \]
        per fitness evaluation. Before the first offspring in $S^*$ is generated, $D(P)$ cannot decrease. Indeed, an offspring outside $S^{\mathrm{loc}}\cup S^*$ is dominated by a solution in $P$ and is discarded. If the offspring belongs to $S^{\mathrm{loc}}$, its objective vector is already represented in $P$, so deleting the offspring itself is a feasible choice. THDM therefore retains a population with total Hamming distance at least $D(P)$. Since every solution in $P$ belongs to $S^{\mathrm{loc}}$, each ordered pair of distinct individuals differs in at most $2k$ prefix bits, and each suffix position contributes at most $\lfloor\mu^2/2\rfloor$ to $D(P)$. Thus, the total increase in $D(P)$ due to beneficial mutations cannot exceed $2k\mu(\mu-1)+l\lfloor\mu^2/2\rfloor$. Dividing this upper bound by the lower bound on the expected increase per evaluation, we obtain
        \[
        \frac{2k\mu(\mu-1)+l\lfloor\mu^2/2\rfloor}
             {4(1-p_c)N/(e\mu n^2)}
        =O\!\left(\frac{(k+l)\mu^3n^2}{(1-p_c)N}\right)
        \]
        as an upper bound on the expected number of fitness evaluations performed while no complementary pair is present.
        
        Adding the bounds for the two cases, the expected running time of Phase~4 is
        $
        O\!\left(
        \frac{\mu^2 4^k}{p_c}
        +\frac{(k+l)\mu^3n^2}{(1-p_c)N}
        \right).
        $
        
        Combining the five phases and substituting $N=n-l$ completes the proof.
    \end{proof}

\subsection{SMS-EMOA with Convex Hull Maximization}

    \begin{proof}   [\textbf{Proof of Theorem~\ref{thm:sms-chm}}]
        The proof uses a similar phase decomposition to that in the proof of the total Hamming distance maximization rule (Theorem~\ref{thm:sms-thd}). The only difference is in Phases~3 and~4, where we now use the convex hull maximization rule to generate sufficient genotypic diversity among the local-front solutions. Phases~1, 2, and~5 together require
        $
            O\!\left(
                \frac{\mu n}{1-p_c}
                \log\frac{l^2(n-l)}{k}
            \right)
        $
        expected fitness evaluations. We therefore analyze only Phases~3 and~4 below.

        \medskip
        \noindent\textbf{Phase~3: Maximizing the prefix convex-hull diversity.}
        
        At the beginning of Phase~3, the population satisfies
        $
        P\subseteq S^{\mathrm{loc}}
        $
        and
        $
        \bm f(P)=F^{\mathrm{loc}}.
        $
        As long as no global Pareto-optimal solution is generated, these properties are preserved. 
        Indeed, a solution outside $S^{\mathrm{loc}}\cup S^*$ is dominated by the represented local Pareto front and cannot survive environmental selection. If a new local Pareto-optimal solution is generated, its objective vector is already represented in $P$, so the temporary population contains a duplicated objective vector with zero hypervolume contribution. Consequently, deleting an individual from $Z_{\min}$ preserves all objective vectors in $F^{\mathrm{loc}}$. Since the objective vectors corresponding to zero and $l$ suffix 1-bits remain represented, both bit values occur at every suffix position. Therefore, throughout Phase~3, the last $l$ positions contribute exactly $l$ to the CHM value, and any change in the CHM value is determined solely by the first $N$ positions.
        
        For each position $i\in[1..N]$, let
        $
        m_i=|\{\bmx\in P\mid x_i=0\}|
        $
        denote the number of individuals having a 0-bit at position $i$. Since every individual has exactly $k$ 0-bits in its first $N$ positions, the total number of prefix 0-bit occurrences is
        $
        \sum_{i=1}^{N}m_i=\mu k.
        $
        We use $D_{\mathrm{CHM}}^{(N)}(P)$ to denote the contribution of the first $N$ positions to the CHM measure. A position contributes one to this measure if both 0-bit and 1-bit occur at that position. For a fixed position $i$, if $m_i=0$, all individuals have a 1-bit at this position; if $m_i=\mu$, all individuals have a 0-bit. In both cases, the position contributes zero to the diversity measure. If $1\le m_i\le\mu-1$, at least one individual has a 0-bit and at least one individual has a 1-bit, so the position contributes one. Therefore, we have
        \[
            D_{\mathrm{CHM}}^{(N)}(P)
            =
            \sum_{i=1}^{N}
            \mathbf{1}[1\le m_i\le\mu-1]
            =
            \left|
                \left\{
                    i\in[1..N]
                    \mid
                    1\le m_i\le\mu-1
                \right\}
            \right|.
        \]
        The last equality holds because the indicator function contributes one for every position satisfying $1\le m_i\le\mu-1$ and zero for every other position. Every position counted by $D_{\mathrm{CHM}}^{(N)}(P)$ contains at least one 0-bit among the individuals in $P$. Since the population contains exactly $\mu k$ 0-bits in the first $N$ positions and there are only $N$ prefix positions, we have
        $
            D_{\mathrm{CHM}}^{(N)}(P)
            \le
            \min\{\mu k,N\}.
        $
        Under the assumption $\mu\le N/k$, we have $\mu k\le N$. Hence, the maximum possible value of $D_{\mathrm{CHM}}^{(N)}(P)$ is $\mu k$, which is attained when the $\mu k$ prefix 0-bit occurrences are placed at $\mu k$ distinct positions. We therefore define the potential function by
        \[
            V(P)
            =
            \mu k-D_{\mathrm{CHM}}^{(N)}(P).
        \]
        Thus, $V(P)$ measures the difference between the current prefix CHM value and its maximum value. To interpret this potential more explicitly, consider a position $i$ with $1\le m_i\le\mu-1$. Although this position contains $m_i$ 0-bits, one 0-bit is sufficient for both bit values to occur at this position, so the remaining $m_i-1$ 0-bits do not provide any additional contribution to $D_{\mathrm{CHM}}^{(N)}(P)$. If $m_i=\mu$, all individuals have a 0-bit at position $i$, so this position does not contribute to $D_{\mathrm{CHM}}^{(N)}(P)$ and all its $\mu$ 0-bits provide no contribution. Therefore, the potential can be expressed by
        \[
            V(P)
            =
            \sum_{\substack{i\in[1..N]\\1\le m_i\le\mu-1}}
            (m_i-1)
            +
            \sum_{\substack{i\in[1..N]\\m_i=\mu}}
            m_i.
        \]
        We call these $V(P)$ 0-bits \textit{redundant} with respect to the prefix CHM-diversity measure. In particular, if $V(P)>0$, there exists a position $i\in[1..N]$ containing at least two 0-bits, i.e., $m_i\ge2$.

        We next show that $V(P)>0$ also implies the existence of a prefix position containing only 1-bits. Suppose, to the contrary, that every prefix position contains at least one 0-bit. Then
        $
            \mu k
            =
            \sum_{i=1}^{N}m_i
            \ge
            N.
        $
        Since $\mu k\le N$, equality must hold, and thus $m_i=1$ for every $i\in[1..N]$. It follows that both bit values occur at all $N$ prefix positions and
        $
            D_{\mathrm{CHM}}^{(N)}(P)
            =
            N
            =
            \mu k,
        $
        which implies $V(P)=0$, a contradiction. Hence, whenever $V(P)>0$, there exists a position $j\in[1..N]$ such that $m_j=0$.
        
        We now consider the mutation that decreases the potential. Consider a redundant 0-bit at position $i$ in an individual $\bmy\in P$, where $m_i\ge2$, and let $j$ be a position satisfying $m_j=0$. Since all individuals have a 1-bit at position $j$, we have $y_j=1$. Let $\bmy'$ be obtained from $\bmy$ by flipping $y_i$ from 0 to 1 and $y_j$ from 1 to 0, while leaving all other bits unchanged. This mutation preserves the number of prefix 0-bits and does not change the last $l$ bits. Hence,
        \[
            \bmy'\in S^{\mathrm{loc}},
            \qquad
            \bm f(\bmy')=\bm f(\bmy),
            \qquad
            \bmy'^{(l)}=\bmy^{(l)}.
        \]
        Let
        $
        P'=(P\setminus\{\bmy\})\cup\{\bmy'\}.
        $
        Before the mutation, all individuals have a 1-bit at position $j$, so this position does not contribute to $D_{\mathrm{CHM}}^{(N)}(P)$. After the mutation, both bit values occur at position $j$, and its contribution becomes one. Moreover, since $m_i\ge2$, at least one individual still has a 0-bit at position $i$ after replacing $\bmy$ by $\bmy'$. If $2\le m_i\le\mu-1$, both bit values continue to occur at position $i$, so its contribution remains unchanged. If $m_i=\mu$, changing $y_i$ from 0 to 1 makes both bit values occur at position $i$, so its contribution also increases by one. Therefore,
        \[
            D_{\mathrm{CHM}}^{(N)}(P')
            -
            D_{\mathrm{CHM}}^{(N)}(P)
            \ge1,
        \]
        and consequently $V(P')\le V(P)-1$.

        We next show that environmental selection preserves this improvement. Let $Q=P\cup\{\bmy'\}$. Since $\bmy$ and $\bmy'$ have the same objective vector, both belong to the set of candidates with minimum hypervolume contribution. Deleting $\bmy'$ restores the original population $P$, whereas deleting $\bmy$ gives $P'$. The suffix contribution to the CHM value is fixed at $l$ throughout Phase~3, so $P'$ has a total CHM value at least one larger than that of $P$. Since the CHM rule selects a deletion that maximizes the CHM value of the remaining population, the selected population has a CHM value at least that of $P'$. Its prefix CHM value is therefore at least $D_{\mathrm{CHM}}^{(N)}(P')$, and the mutation decreases $V(P)$ by at least one.

        The same argument shows that the potential cannot increase in any other iteration. Deleting a newly generated local Pareto-optimal offspring restores the current population and is always a feasible candidate deletion. Hence, the population selected by CHM cannot have a smaller total CHM value than the current population. Since the suffix contribution remains fixed at $l$, its prefix CHM value cannot decrease, and thus $V(P)$ cannot increase. If a global Pareto-optimal solution is generated, Phase~3 ends immediately.

        We now estimate the expected decrease of the potential. For each of the $V(P)$ redundant 0-bits, consider the mutation defined above using a fixed position $j$ with $m_j=0$. The required event selects the individual containing this 0-bit, does not apply crossover, flips exactly positions $i$ and $j$, and leaves all other bits unchanged. Its probability is at least
        \[
            \frac{1}{\mu}(1-p_c)
            \frac{1}{n^2}
            \left(1-\frac1n\right)^{n-2}
            \ge
            \frac{1-p_c}{e\mu n^2}.
        \]
        The events associated with different redundant 0-bits are mutually exclusive because they require different selected individuals or different flipped positions. Let $P_t$ and $P_{t+1}$ denote the populations before and after one iteration, respectively. Since each of these events decreases the potential by at least one and all other iterations do not increase it,
        \[
            \mathbb{E}\!\left[
                V(P_t)-V(P_{t+1})
                \mid P_t=P
            \right]
            \ge
            \frac{1-p_c}{e\mu n^2}V(P).
        \]
        Thus, $V(P)$ satisfies the multiplicative drift condition with drift coefficient
        $
            \delta
            =
            \frac{1-p_c}{e\mu n^2}.
        $
        The potential is at most $\mu k$, and its minimum positive value is 1. By the multiplicative drift theorem~\cite{doerrmulti}, the expected number of fitness evaluations until $V(P)=0$ is
        \[
            O\!\left(
                \frac{1}{\delta}\log(\mu k)
            \right)
            =
            O\!\left(
                \frac{\mu n^2\log(\mu k)}
                {1-p_c}
            \right).
        \]

        \medskip
        \noindent\textbf{Phase~4: Finding the first global Pareto-optimal solution.}
        
        At the end of Phase~3,
        $
            D_{\mathrm{CHM}}^{(N)}(P)=\mu k.
        $
        The population contains exactly $\mu k$ prefix 0-bits in total. Since these 0-bits are distributed over $\mu k$ positions contributing to $D_{\mathrm{CHM}}^{(N)}(P)$, every such position contains exactly one 0-bit. Therefore, no two distinct individuals share a prefix 0-bit position, and any two distinct individuals $\bmx,\bmy\in P$ satisfy
        $
            H(\bmx^{(N)},\bmy^{(N)})=2k.
        $
        The probability that the two selected parents are distinct is $(\mu-1)/\mu$. Conditional on selecting two distinct parents, uniform crossover chooses the 1-bit at each of their $2k$ differing prefix positions with probability $4^{-k}$. The subsequent mutation leaves the first $N$ bits unchanged with probability at least
        $
            \left(1-\frac1n\right)^N
            \ge
            \left(1-\frac1n\right)^{n-1}
            \ge
            \frac1e.
        $
        Since $\mu\ge l+1\ge2$, the probability of generating a solution in $S^*$ in one iteration is at least
        $
            p_c
            \frac{\mu-1}{\mu}
            \frac{1}{4^k}
            \frac1e
            \ge
            \frac{p_c}{2e4^k}.
        $
        Hence, Phase~4 requires
        $
            O\!\left(
                \frac{4^k}{p_c}
            \right)
        $
        expected fitness evaluations.
        
        Combining the bounds for all phases and substituting $N=n-l$ gives
        \[
            O\!\left(
                \frac{\mu n}{1-p_c}
                \log\frac{l^2(n-l)}{k}
                +
                \frac{\mu n^2\log(\mu k)}
                {1-p_c}
                +
                \frac{4^k}{p_c}
            \right),
        \]
        which proves the theorem.
    \end{proof}

\subsection{SMS-EMOA with Hamming Fitness Sharing}


    \begin{proof}   [\textbf{Proof of Theorem~\ref{thm:sms-hfs}}]
        The proof follows the same five-phase decomposition as that for the THDM tie-breaking rule. Phases~1, 2, and~5 follow the same arguments as in the proof of Theorem~\ref{thm:sms-thd}. Once Phase~3 produces two local Pareto-optimal solutions with prefix Hamming distance $2k$, the analysis of Phase~4 is also identical. It therefore remains to show that HFS with $\sigma\ge 2k+l$ makes the same environmental-selection decisions as THDM during Phase~3.

        Let $R$ be the population before environmental selection, and let $Z_{\min}\subseteq R$ denote the set of individuals having the smallest hypervolume contribution in the last nondominated front. During Phase~3, the current population consists only of local Pareto-optimal solutions. For every such solution $\bmx$, its first $N$ bits contain exactly $k$ zero-bits. Hence, for any two local Pareto-optimal solutions $\bmx,\bmy\in R$,
        $
            H\left(\bmx^{(N)},\bmy^{(N)}\right)\le 2k.
        $
        Their last $l$ bits differ in at most $l$ positions, and consequently
        \[
            H(\bmx,\bmy)
            \le
            H\left(\bmx^{(N)},\bmy^{(N)}\right)+l
            \le 2k+l
            \le \sigma.
        \]
        Therefore, the sharing function is not truncated for any pair of solutions relevant to tie-breaking in Phase~3, and
        \[
            1-\operatorname{sh}(\bmx,\bmy)
            =
            \frac{H(\bmx,\bmy)}{\sigma}.
        \]

        We next show that the HFS rule is equivalent to the total Hamming distance maximization rule. For every $\bmz\in Z_{\min}$, we have
        \begin{align*}
            D_{\mathrm{HFS}}(R\setminus\{\bmz\})
            &=
            \sum_{\bmx\in R\setminus\{\bmz\}}
            \sum_{\bmy\in R\setminus\{\bmz\}}
            \left(1-\operatorname{sh}(\bmx,\bmy)\right)\\
            &=
            \frac{1}{\sigma}
            \sum_{\bmx\in R\setminus\{\bmz\}}
            \sum_{\bmy\in R\setminus\{\bmz\}}
            H(\bmx,\bmy)\\
            &=
            \frac{1}{\sigma}
            D_{\mathrm{THDM}}(R\setminus\{\bmz\}).
        \end{align*}
        Since $1/\sigma$ is a positive constant independent of $\bmz$, it follows that
        \[
            \arg\max_{\bmz\in Z_{\min}}
            D_{\mathrm{HFS}}(R\setminus\{\bmz\})
            =
            \arg\max_{\bmz\in Z_{\min}}
            D_{\mathrm{THDM}}(R\setminus\{\bmz\}).
        \]
        Hence, whenever HFS is invoked during Phase~3, it makes exactly the same deletion decision as the total Hamming distance maximization rule. This is the same equivalence as that established by Lemma~4.3 of~\cite{dang2016escaping}, adapted here to the hypervolume-based tie-breaking step of SMS-EMOA.

        It follows that the complete Phase~3 analysis of Theorem~\ref{thm:sms-thd} applies unchanged. In particular, the expected number of fitness evaluations until the population contains two local Pareto-optimal solutions whose first $N$ bits have Hamming distance $2k$ is
        $
            O\left(
                \frac{(k+l)\mu^3n^2}
                {N(1-p_c)}
            \right).
        $
        Such two solutions have disjoint sets of zero-bit positions in their first $N$ bits. Selecting them as parents and choosing the 1-bit at all their $2k$ differing prefix positions under uniform crossover produces a global Pareto-optimal solution. As shown in the proof of Theorem~\ref{thm:sms-thd}, the expected number of fitness evaluations for this event is
        $O\left(\frac{\mu^2 4^k}{p_c} +\frac{(k+l)\mu^3 n^2}{(1-p_c)N}\right)$.

        The remaining phases are identical to those of Theorem~\ref{thm:sms-thd} and require in total
        $
            O\left(
                \frac{\mu n}{1-p_c}
                \log\frac{l^2N}{k}
            \right)
        $
        expected fitness evaluations. Summing the bounds for all phases proves that the expected number of fitness evaluations for finding the entire Pareto front is
        \[
            O\left(
                \frac{\mu n}{1-p_c}
                \log\frac{l^2N}{k}
                +
                \frac{(k+l)\mu^3n^2}
                {N(1-p_c)}
                +
                \frac{\mu^2 4^k}{p_c}
            \right).
        \]
    \end{proof}

\subsection{SMS-EMOA without Crossover}

    \begin{proof}   [\textbf{Proof of Theorem~\ref{thm:sms-no-crossover}}]
        The proof follows the same phase decomposition as that for SMS-EMOA with crossover. Since the corresponding phases have already been analyzed in detail, we only summarize their running times and explain the transition from the local to the global Pareto front, which is now achieved solely by mutation. Let $N=n-l$. 

        The expected number of fitness evaluations required to find the first local Pareto-optimal solution is
        $
            O\!\left(
                \mu n\log\frac{N}{k}
            \right).
        $
        Starting from this solution, covering all objective vectors in $F^{\mathrm{loc}}$ and filling the population with local Pareto-optimal solutions requires
        $
            O(\mu n\log l)
        $
        expected fitness evaluations. If a global Pareto-optimal solution is found before these phases are completed, the remaining running time can only decrease.

        Once the population contains local Pareto-optimal solutions, a solution in $S^*$ can be generated directly by mutation. In particular, select any local Pareto-optimal solution $\bmx\in P$, flip its $k$ prefix 0-bits, and leave all other bits unchanged. The probability of this event in one iteration is at least
        $
            \frac{1}{\mu}
            \left(\frac{1}{n}\right)^k
            \left(1-\frac{1}{n}\right)^{n-k}
            \ge
            \frac{1}{e\mu n^k}.
        $
        The resulting offspring has an all-1 prefix and therefore belongs to $S^*$. Hence, the expected number of fitness evaluations required to generate the first global Pareto-optimal solution is
        $
            O(\mu n^k).
        $
        
        Finally, once the first objective vector in $F^*$ has been found, Lemma~\ref{lem:global-vector-preservation} ensures that every subsequently discovered global Pareto-optimal objective vector is preserved. The remaining vectors in $F^*$ can be obtained by successively flipping one of the last $l$ bits, which requires
        $
            O(\mu n\log l)
        $
        expected fitness evaluations.
        
        Combining these bounds and using $N=n-l$, we obtain
        \[
        \begin{aligned}
            &O\!\left(
                \mu n\log\frac{N}{k}
                +
                2\mu n\log l
                +
                \mu n^k
            \right)
            =
            O\!\left(
                \mu n\log\frac{l^2(n-l)}{k}
                +
                \mu n^k
            \right),
        \end{aligned}
        \]
        which proves the theorem.
    \end{proof}

\end{document}